%% file: main.tex
\documentclass[twocolumn]{IEEEtran}

\usepackage[pdftex]{graphicx} 
\usepackage{amsmath} 
\usepackage{algorithmic}
\usepackage{array} 
\usepackage[caption=false,font=footnotesize]{subfig} 
\usepackage{dblfloatfix}
\usepackage{url} 

\usepackage{microtype}
\usepackage[utf8]{inputenc} 
\usepackage[T1]{fontenc}    
\usepackage{paralist} 
\usepackage{marvosym} 
\usepackage{bm} 
\usepackage{bbm} 
\usepackage{amssymb}   
\usepackage{mathrsfs} 
\usepackage{tabularray} 
\UseTblrLibrary{booktabs}       
\usepackage{tabularx} 
\usepackage[flushleft]{threeparttable} 
\usepackage{colortbl} 
\usepackage{makecell} 
\usepackage{multirow} 
\usepackage{nicefrac} 
\usepackage[dvipsnames]{xcolor} 
\usepackage{soul} 
\setul{0.5ex}{0.3ex}

\definecolor{citecolor}{RGB}{34,139,34}
\usepackage[breaklinks=true,letterpaper=true,colorlinks,
    citecolor=citecolor,bookmarks=false]{hyperref}

\usepackage{cleveref}  
\crefformat{figure}{Fig.~#2#1#3}
\crefformat{equation}{Eq.~(#2#1#3)}
\crefformat{table}{Table~#2#1#3}
\crefformat{section}{Section~#2#1#3}
\crefformat{algorithm}{Algorithm~#2#1#3}
\crefformat{appendix}{Appendix #2#1#3}
\crefformat{subsection}{subsection~#2#1#3}
\usepackage{cellspace}
\usepackage[numbers,sort&compress]{natbib} 

\usepackage{xspace} 

\usepackage{pifont} 
\definecolor{Gray}{rgb}{0.9,0.9,0.9}
\definecolor{LightCyan}{rgb}{0.88,1,1}
\newcolumntype{a}{>{\columncolor{Gray}}c}
\newcolumntype{b}{>{\columncolor{white}}c}

\begin{document}

\setlength{\abovedisplayskip}{.5\baselineskip} 
\setlength{\belowdisplayskip}{.5\baselineskip} 

\title{Saliency-Conditioned Nonlinear Representation Learning for Infrared Small Target Detection}


\input{contents/1-authors.tex}

\maketitle

\input{contents/2-abstract.tex}
\input{contents/3-introduction.tex}

\input{contents/4-related-work.tex}

\input{contents/5-method.tex}

\input{contents/6-experiment.tex}

\input{contents/8-conclusion.tex}

\small
\bibliographystyle{IEEEtran}
\bibliography{./reference.bib}

\end{document}

%% file: contents/1-authors.tex

\author{
  Yiming~Zhu,
  Jianuo Chen,
  Shuai~Yuan,
  Yecheng Zhao,
  Meng~Yang,
  Lang~Wu,
  Guangmang~Cui and
  Jufeng~Zhao

  \thanks{
    This work was supported by
      the National Natural Science Foundation of China (No. 62075169, 62003247 and 62061160370), 

    %
    and the Key Research and Development Program 2021BBA235 of Hubei Province.
    \emph{(Corresponding author: Jufeng Zhao)}
    }

}

%% file: contents/2-abstract.tex

\begin{abstract}
Infrared small target detection (IRSTD) plays a critical role in long-range early warning and low-altitude surveillance. However, many existing IRSTD methods struggle to discriminate dim targets embedded in complex backgrounds, because target-related information is generally used only as a weighting or enhancement signal, while nonlinear mappings are applied uniformly across target and background regions. To tackle this issue, we investigate IRSTD from the perspective of saliency-conditioned nonlinear representation learning problem driven by target-relevance modulation and propose a Saliency-Guided Kolmogorov–Arnold Network (SG-KAN). Specifically, a differentiable local contrast-enhanced axial attention module (DLCE-Attn) is first designed to extract local discriminative cues via multi-scale center–surround differences and finite-difference responses, while capturing long-range context through axial attention. A saliency-guided KAN bottleneck (SG-KANB) is then introduced to apply complementary input modulation before branch-specific transformations. Within SG-KANB, an infrared-oriented sparse sine KAN layer (IR-SSKAL) with a bounded input domain aligns intermediate feature inputs with the function grid, and a stop-gradient operation on the background gating weights establishes asymmetric gradient feedback to couple forward representation formation with conditioning-signal learning. Extensive experiments on public IRSTD benchmarks demonstrate that SG-KAN achieves competitive detection accuracy and favorable robustness, and ablation studies validate the effectiveness of the proposed components.

\end{abstract}

\vspace{-1\baselineskip}

%% file: contents/3-introduction.tex

\section{Introduction} \label{sec:introduction}










\IEEEPARstart{I}{nfrared} small target detection (IRSTD) is a key technology in long-range early warning, low-altitude surveillance, and intelligent sensing systems, providing essential support for target discovery, tracking, and recognition in complex environments~\cite{kou2023infrared, zhao2022single}. Owing to its passive sensing mechanism, infrared imaging remains effective in low-light and long-range scenarios. However, owing to the imaging distance, optical resolution, and challenging sensing conditions, infrared small targets typically occupy only a few pixels and lack rich texture and structural information. Their responses are also susceptible to interference from clouds, sea clutter, terrestrial backgrounds, and sensor noise~\cite{li2022dense,zhang2022isnet}. These factors substantially reduce target--background separability, giving rise to both missed detections and false alarms~\cite{wang2019miss}. Therefore, accurately identifying and localizing dim targets in complex backgrounds remains a significant challenge in infrared visual perception.

\begin{figure}
    \centering
    \includegraphics[width=1\linewidth]{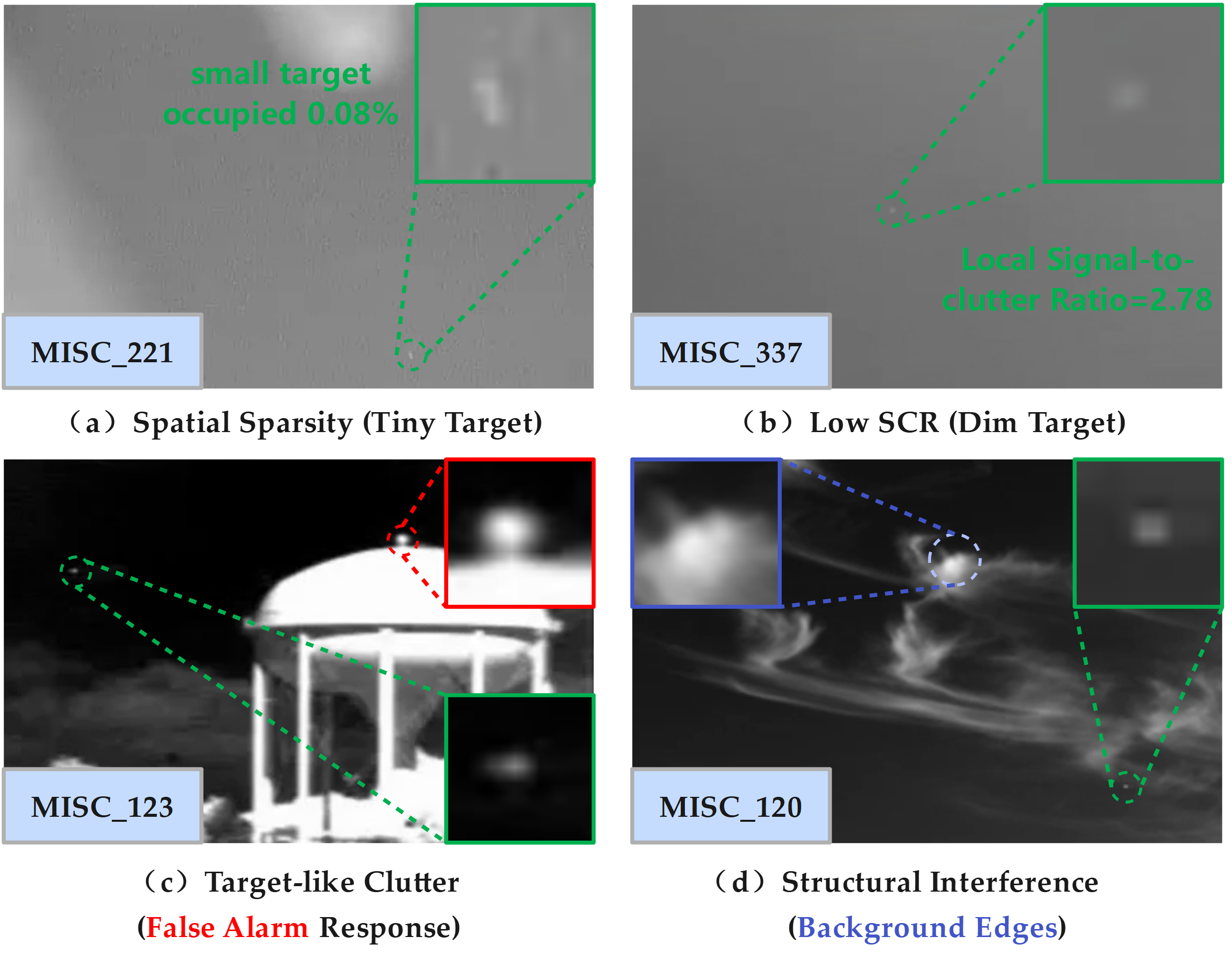}
    \caption{Representative IRSTD challenges illustrated using SIRST samples~\cite{dai2021asymmetric}: (a) spatial sparsity, (b) low SCR, (c) target-like clutter, and (d) structural interference.}
    \label{fig:fig1irstd_challenges}
\end{figure}


\begin{figure*}
    \centering
    \includegraphics[width=1.0\linewidth]{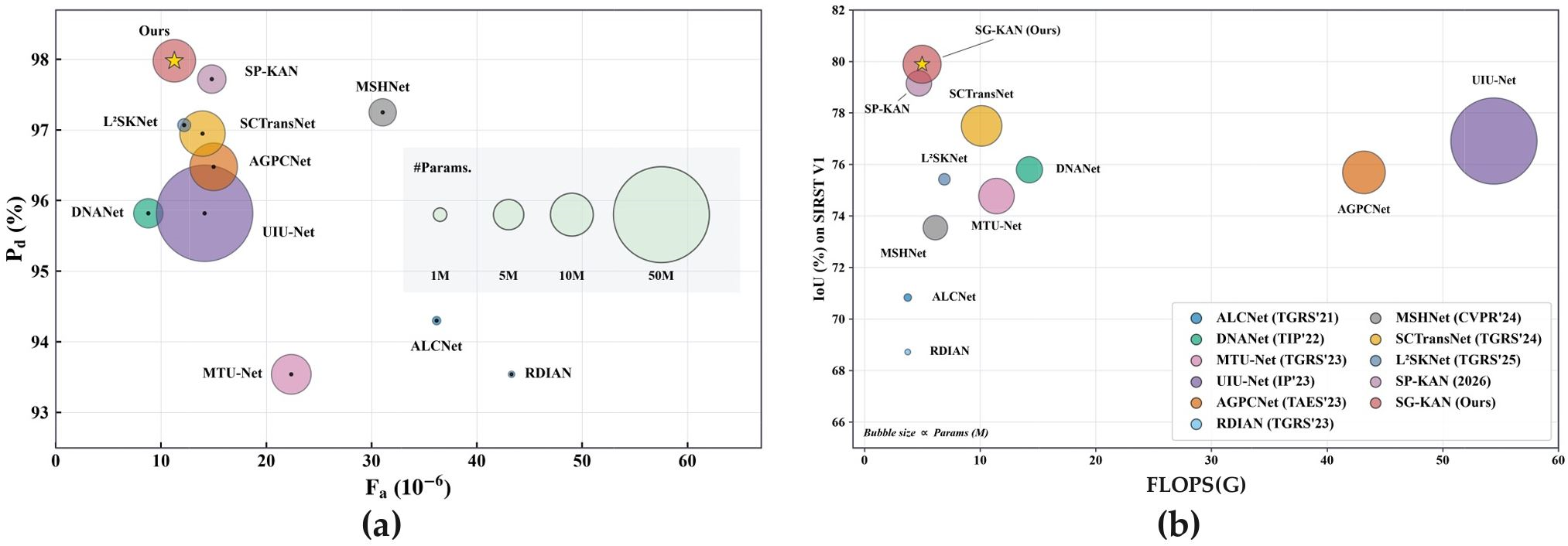}
    \caption{Comparison of (a) probability of detection and false alarm rate, (b) intersection over union (IoU) and efficiency (FLOPs) of mainstream IRSTD methods on the SIRST-v1 dataset. The radius of each circle indicates the parameter count (Params) of each method.}
    \label{fig:fig2blob}
\end{figure*}








More specifically, the challenges of IRSTD arise largely from the pronounced imbalance between sparse target responses and extensive background regions. 
\textbf{First}, as illustrated in Fig.~\ref{fig:fig1irstd_challenges}(a), infrared small targets exhibit pronounced spatial sparsity, often occupying less than $0.15\%$ of the image area~\cite{zhao2022single}. Without appropriate constraints, the overwhelming number of background samples may dominate feature learning, making it difficult for the network to adequately capture sparse target information~\cite{sudre2017generalised}. 
Second, as illustrated in Fig.~\ref{fig:fig1irstd_challenges}(b), infrared small targets exhibit a low signal-to-clutter ratio (SCR). Their radiometric responses differ only slightly from those of the surrounding background, and they lack reliable shape and texture cues, making them easily confused with cloud edges, sea-surface reflections, and other locally bright distractors~\cite{li2022dense, wu2026isolation}. 
In addition, As illustrated in Fig.~\ref{fig:fig1irstd_challenges}(c), optical point-spread and image-sampling effects can cause some unresolved targets to exhibit weak, locally smooth responses concentrated around their centers, which will cause false alarms.
Furthermore, as illustrated in Fig.~\ref{fig:fig1irstd_challenges} (d), complex backgrounds contain extensive redundant structures and localized abrupt variations~\cite{gao2013infrared,li2026dhif}. 
These characteristics require detection models to preserve sparse, weak target responses while exploiting background context to distinguish local distractors from true targets. Consequently, beyond enhancing overall feature representation, determining how learned target relevance can regulate the roles of different representation pathways is also an important issue in improving IRSTD performance.








Research on IRSTD has evolved from traditional handcrafted approaches to deep learning-based methods. Traditional methods primarily enhance target responses using handcrafted priors, including local contrast measures~\cite{chen2013local}, low-rank and sparse decomposition~\cite{gao2013infrared,dai2017reweighted}, and morphological filtering~\cite{bai2010analysis}. However, their performance can be sensitive to fixed parameter settings and variations in complex backgrounds~\cite{yuan2026seeing}. In recent years, deep learning methods have substantially advanced IRSTD through data-driven feature extraction and multi-scale fusion \cite{zhu2025toward}. For example, ACM~\cite{dai2021asymmetric}, DNANet~\cite{li2022dense}, and ISNet~\cite{zhang2022isnet} improve target representations through cross-layer contextual modulation, dense nested feature interactions, and shape-aware modeling, respectively. Furthermore, Transformer-based~\cite{yuan2024sctransnet, huang2025dstransnet, hu2025datransnet} and Mamba-based~\cite{chen2024mimistd} architectures provide richer representations for target identification in complex backgrounds through long-range dependency modeling and contextual interactions. 
These methods mainly improve representation capacity through architectural design, contextual interaction, or feature fusion. Although target-related cues have been widely explored for feature enhancement and contextual modeling, their role in conditioning the inputs to nonlinear mappings remains underexplored. In contrast, we ask whether target relevance can act as a conditioning variable that regulates the inputs and contributions of different nonlinear mapping pathways.







Kolmogorov--Arnold networks (KANs) construct complex nonlinear mappings through learnable univariate functions, providing a function parameterization distinct from that of conventional multilayer perceptrons (MLPs)~\cite{liu2025kan}. In recent years, KANs have been applied to image segmentation~\cite{li2025ukan} and infrared small target detection~\cite{yan2025pknet,wu2026kpfnet,yuan2026spkan}. In particular, SP-KAN combines sparse sine-based nonlinear modeling with complementary local spatial features, demonstrating the potential of KANs for representing dim targets~\cite{yuan2026spkan}. However, existing KAN-based detection frameworks primarily focus on nonlinear operator design, architectural interactions, and feature fusion, leaving further scope for differentiated function modeling between target and background regions. In complex backgrounds, a uniform nonlinear processing strategy may cause target-related features and extensive background features to jointly undergo complex function mappings without explicitly exploiting their different representation requirements \cite{chen2026dcganet}. Accordingly, this work shifts the emphasis from constructing nonlinear representations to learning nonlinear representations conditioned on saliency.







Our central motivation is to treat saliency as a conditioning variable for nonlinear representation learning, rather than merely as a weighting signal for feature enhancement. Specifically, learned target relevance can modulate feature inputs before mapping, enabling the KAN branch and a lightweight background branch to form differentiated representations while preserving target cues and background context through their complementary roles. However, as shown in Fig. \ref{fig:fig1irstd_challenges}, infrared small targets do not necessarily exhibit the strongest local responses, and cloud edges or other bright distractors may also be highly salient~\cite{dai2021attentional, zhu2024toward}. Therefore, estimating the conditioning signal requires the integration of local contrast and long-range context, rather than relying solely on local intensity differences. Moreover, when the same saliency signal modulates two representation pathways, its learning is jointly influenced by gradient feedback from both pathways \cite{wang2020axial}. To this end, we preserve complementary input modulation in the forward pass while differentiating the direct gradient feedback from the two pathways to saliency estimation during backpropagation. Thus, saliency conditioning governs not only how features enter nonlinear mappings \cite{perez2018film}, but also how the conditioning signal itself is optimized, linking forward representation formation with backward learning.







Based on these considerations, we propose saliency-Guided Kolmogorov–Arnold Network (SG-KAN), a saliency-conditioned nonlinear representation learning framework for infrared small target detection in complex backgrounds. First, during hierarchical encoding, we introduce a differentiable local contrast-enhanced axial attention module (DLCE-Attn). It extracts local discriminative cues through multi-scale center--surround differences and finite-difference responses, while capturing long-range context through attention along the height and width axes, thereby enhancing target-related features in complex backgrounds. Second, a saliency-guided KAN bottleneck (SG-KANB) is introduced at the network bottleneck and early decoding stages. A lightweight prediction head estimates target-relevance weights from the features, allowing different mappings to play differentiated roles in target-related and background-dominated regions. In addition, the KAN pathway adopts an infrared-oriented sparse sine KAN layer (IR-SSKAL) that aligns intermediate feature inputs with the underlying function grid through a bounded-domain transformation. As shown in Fig. \ref{fig:fig2blob}, SG-KAN achieves SOTA performance while maintaining a relatively balanced computational load. These components establish a coordinated modeling process that links local discriminative enhancement, target-relevance estimation, and differentiated function mappings.







The contributions of this paper are summarized as follows:
\begin{itemize}
    \item We formulate IRSTD as a saliency-conditioned nonlinear representation learning problem and propose SG-KAN. Unlike methods that use target-related information only for feature weighting/enhancement, SG-KAN uses estimated target relevance to condition the inputs and contributions of different nonlinear mapping pathways.

    \item We design DLCE-Attn, which combines multi-scale center–surround differences, finite-difference responses, and axial contextual features via residual fusion, providing complementary local–global representations for target-relevance estimation.

    \item We introduce SG-KANB, which applies complementary input modulation to nonlinear KAN and lightweight background pathways. A bounded-domain sparse sine mapping aligns intermediate feature inputs with the function grid, while asymmetric gradient feedback regulates the learning of the saliency conditioning signal. 
\end{itemize}

%% file: contents/4-related-work.tex

\section{Related Work} \label{sec:related}

\subsection{CNN-based IRSTD methods}

Early advances in deep learning-based infrared small target detection (IRSTD) were primarily driven by CNN architectures. Through learnable local convolutional kernels, CNNs adaptively extract multi-scale features, providing a more flexible means of representing dim targets. Unlike traditional methods that rely on handcrafted priors, such as local contrast, low-rank decomposition, and morphological filtering, CNN-based IRSTD methods primarily focus on preserving weak target details, facilitating cross-layer feature interactions, and enhancing target--background differences. ACM integrates high-level semantics with low-level details through asymmetric contextual modulation, improving information exchange across feature hierarchies~\cite{dai2021asymmetric}. DNANet employs a dense nested architecture and channel--spatial attention to progressively fuse multi-level features, alleviating the attenuation of tiny target responses in deep networks~\cite{li2022dense}. ISNet incorporates shape information into the detection network and strengthens target structural representations through feature aggregation and edge modeling inspired by Taylor finite differences~\cite{zhang2022isnet}. Recent studies have further explored local saliency priors and adaptive filtering. L$^2$SKNet incorporates center--surround differences into learnable saliency kernels and adopts a multi-scale design to enhance local target--background differences~\cite{wu2025l2sknet}. To address the difficulty of distinguishing true targets from high-frequency interference, such as cloud edges and bright corners, DHiF generates dynamic local filters to model grayscale variations in a region-adaptive manner~\cite{li2026dhif}. Complementing direct discriminative feature learning, RPCANet++ unfolds robust principal component analysis into a learnable network and combines cross-stage background memory with contrast priors to improve sparse target separation~\cite{wu2026rpcanetpp}.

These studies demonstrate that CNNs and related model-driven networks can improve target representations through saliency priors, dynamic filtering, and structural constraints. While these methods primarily focus on spatial feature extraction or target--background separation, this work further investigates how target-related cues can regulate the contributions of subsequent KAN mappings. To this end, SG-KAN uses local contrast and contextual enhancement to establish candidate target representations, and then leverages learned saliency to modulate the contribution of the nonlinear branch.

\subsection{Hybrid-architecture IRSTD methods}


To jointly exploit local details and long-range context, Transformer- and Mamba-based hybrid architectures have been introduced for infrared small target detection \cite{pan2026passnet}. Vision Transformers establish long-range dependencies between pixels or image patches through self-attention. A representative method, SCTransNet, employs a spatial--channel cross Transformer to facilitate cross-layer feature interactions, preserving target-related spatial cues while integrating semantic information~\cite{yuan2024sctransnet}. Meanwhile, Mamba-based methods employ selective state space models to capture long-sequence dependencies with linear complexity. MiM-ISTD adopts a nested Mamba architecture to model dependencies at the levels of local visual words and global visual sentences, providing an efficient representation that combines local perception with long-range interactions for infrared small target detection~\cite{chen2024mimistd}. Research on hybrid architectures has also gradually shifted from expanding contextual coverage toward selecting and leveraging target-related information for guidance. SAIST leverages CLIP and SAM adapted to infrared tasks and introduces target- and scene-related vision--language prompts to enhance target awareness in complex backgrounds~\cite{zhang2025saist}. SCOFM-Net further explores saliency-guided sparse Mamba modeling, incorporating target relevance into state space processing~\cite{qiu2026scofmnet}. These studies introduce input conditioning and saliency awareness into hybrid architectures, enabling target-related information to inform contextual processing.


Notably, SP-KAN explores the integration of Transformers and KANs, using a compressed vision Transformer to capture global context and KAN modules to perform nonlinear modulation~\cite{yuan2026spkan}, demonstrating the effectiveness of combining global context with nonlinear modeling for dim target detection. Unlike these contextual modeling strategies, our work investigates how learned target relevance can condition subsequent KAN-based nonlinear mappings.

\begin{figure*}
    \centering
    \includegraphics[width=1\linewidth]{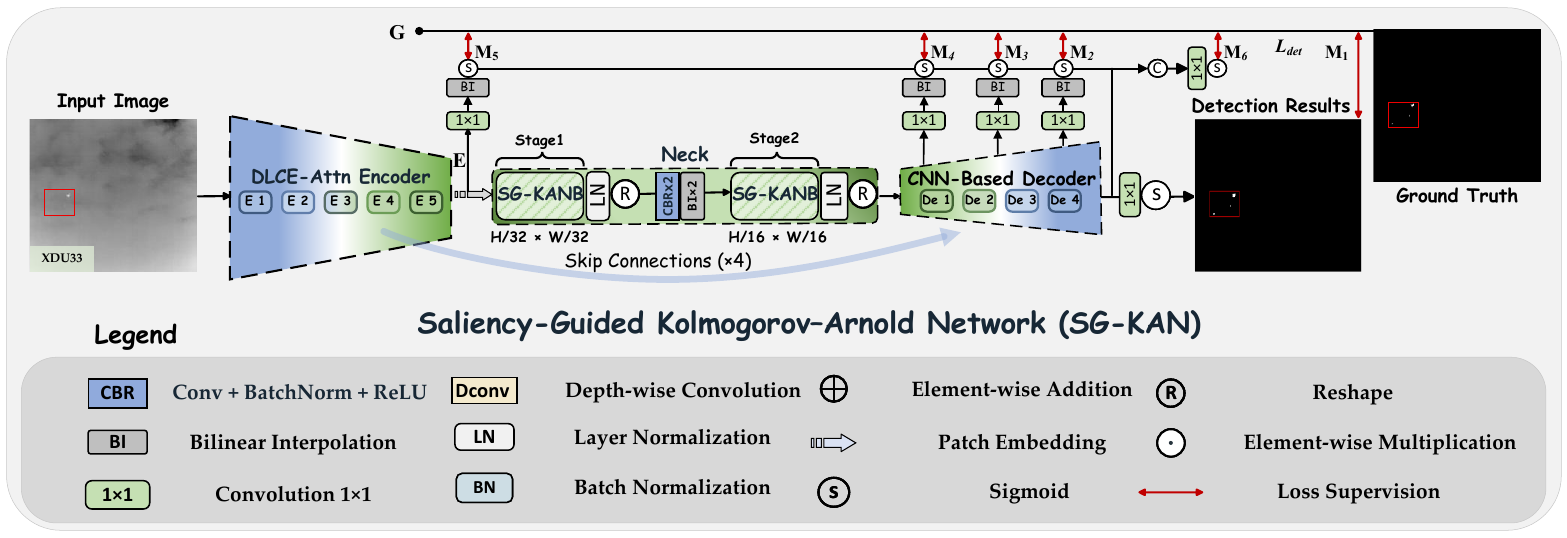}
    \caption{Overview of SG-KAN, consisting of a five-stage DLCE-Attn encoder, two SG-KANB modules at different spatial resolutions, and a CNN-based decoder with skip connections. Deep supervision is employed during training, while only the final prediction is retained during inference.}
    \label{fig:fig3framework}
\end{figure*}

\subsection{Kolmogorov–Arnold networks in image processing}

Kolmogorov-Arnold Networks (KANs) are based on the Kolmogorov-Arnold representation theorem, which decomposes multivariate functions into superpositions of learnable univariate functions, providing an alternative parameterization to conventional MLPs for visual feature representation~\cite{liu2025kan}. In recent years, KANs have demonstrated promising potential in image segmentation, reconstruction, and enhancement. U-KAN integrates KANs into a U-Net architecture for medical image segmentation and generation, while TransUKAN incorporates KANs into the attnetnion projections of Transformers to improve segmentation performance. In visual applications, Convolutional KAN introduces learnable nonlinear functions into local convolutional operations~\cite{bodner2024convkan}, whereas U-KAN incorporates KAN layers into intermediate token representations of a U-shaped architecture and explores their applications in medical image segmentation and generation~\cite{li2025ukan}. These studies extend the visual modeling capabilities of KANs from the perspectives of local operator design and network architecture. Furthermore, KANs have recently been introduced into IRSTD. PKNet explores parallel interactive KAN modeling~\cite{yan2025pknet}, while KPF-Net combines KAN-based perception with feature fusion~\cite{wu2026kpfnet}. IRKAN further employs wavelet functions to parameterize KAN mappings, investigating the adaptability of different functional representations to infrared target detection~\cite{ding2026irkan}. Collectively, these studies advance the task-specific adaptation of KANs for infrared small target detection through architectural interactions, feature fusion, and basis function design.



Among existing KAN-based IRSTD methods, SP-KAN~\cite{yuan2026spkan} is most closely related to our work. While SP-KAN focuses on sparse sine-based nonlinear modeling and complementary feature interactions, SG-KAN further investigates saliency-conditioned input modulation, enabling complementary pathways to form differentiated feature representations according to estimated target relevance. This design alleviates the inherent difficulty of KANs in distinguishing faint targets from heavy background interference, and delivers more discriminative representations.

%% file: contents/5-method.tex

\section{Method} \label{sec:method}

\subsection{Overall Architecture of SG-KAN}












As illustrated in Fig.~\ref{fig:fig3framework}, SG-KAN adopts a five-stage U-shaped encoder--decoder architecture. Given an input image $I\in\mathbb{R}^{B\times1\times H\times W}$, the encoder extracts hierarchical features with channel dimensions of $\{16,32,64,128,256\}$, where DLCE-Attn integrates local contrast and axial contextual information at each stage. At the encoder--decoder transition, two SG-KANB modules independently perform saliency-conditioned representation learning at spatial resolutions of $H/32\times W/32$ and $H/16\times W/16$, respectively. The resulting representations are progressively restored through four CNN-based decoding stages with skip connections. Deep supervision is employed during training, while only the final prediction is retained during inference.


\begin{figure*}
    \centering
    \includegraphics[width=1\linewidth]{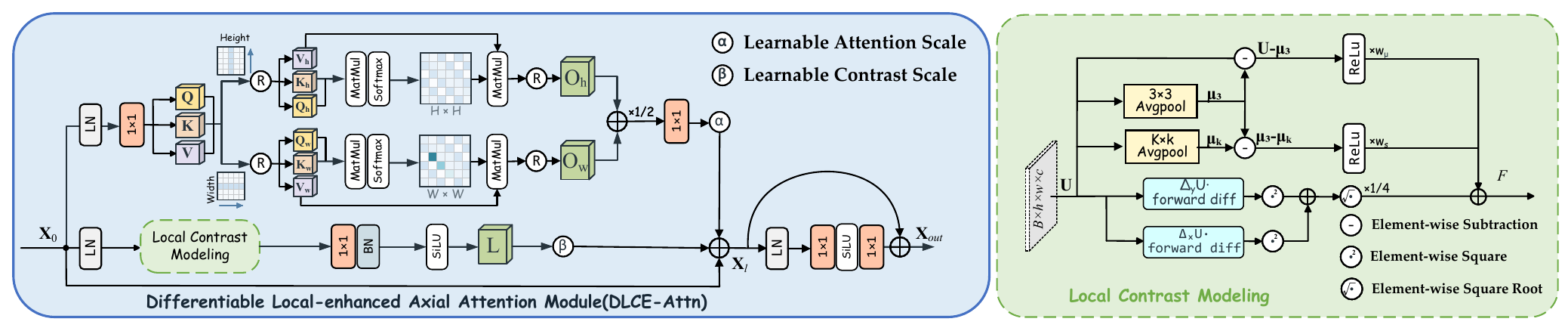}
    \caption{Architecture of the differentiable local contrast-enhanced axial attention module (DLCE-Attn), integrating multi-scale local contrast modeling with axial contextual interactions.}
    \label{fig:fig4SG_KANB}
\end{figure*}

\subsection{Differentiable Local Contrast-Enhanced Axial Attention}
\label{sec:dlce}















To alleviate the ambiguity of local contrast cues in structured backgrounds, DLCE-Attn integrates multi-scale contrast modeling with axial contextual interactions, as illustrated in Fig.~\ref{fig:fig4SG_KANB}. Given an input feature map $F\in\mathbb{R}^{B\times C\times H\times W}$, the contrast branch first applies layer normalization to obtain $\hat{F}_c=\mathrm{LN}_c(F)$. We then extract two complementary contrast responses:
\begin{equation}
\begin{aligned}
C_{\mu} &= \mathrm{ReLU}\left(\hat{F}_c-\mathrm{AvgPool}_{3}(\hat{F}_c)\right),\\
C_s &= \mathrm{ReLU}\left(\mathrm{AvgPool}_{3}(\hat{F}_c)
-\mathrm{AvgPool}_{k_s}(\hat{F}_c)\right),
\end{aligned}
\label{eq:dlce_contrast}
\end{equation}
where $C_{\mu}$ captures fine-grained local deviations, while $C_s$ characterizes center--surround differences at a larger spatial scale. To further characterize local variations, we introduce a finite-difference gradient magnitude:
\begin{equation}
E=\sqrt{(\Delta_x\hat{F}_c)^2+(\Delta_y\hat{F}_c)^2+\epsilon},
\label{eq:dlce_gradient}
\end{equation}
where $\Delta_x$ and $\Delta_y$ denote horizontal and vertical finite differences, respectively, and $\epsilon$ is a small constant for numerical stability. Considering the varying spatial resolutions of hierarchical features, the contrast responses are combined in a stage-dependent manner:
\begin{equation}
R_s=
\begin{cases}
C_s+0.5C_{\mu}+0.25E, & s\in\{1,2,3\},\\
C_{\mu}+0.25E, & s\in\{4,5\},
\end{cases}
\label{eq:dlce_multiscale}
\end{equation}
where the surrounding kernel size $k_s$ is set to $7$ for the first two stages and $5$ for the third stage. For the last two stages, the larger-scale center-surround response is omitted. The resulting contrast representation is further refined by a $1\times1$ convolution followed by batch normalization and a SiLU activation, yielding $\mathcal{C}(\hat{F}_c)$. This stage-adaptive formulation enables the network to capture local intensity differences at different spatial scales while retaining fine-grained variation cues.

\begin{figure*}
    \centering
    \includegraphics[width=0.85\linewidth]{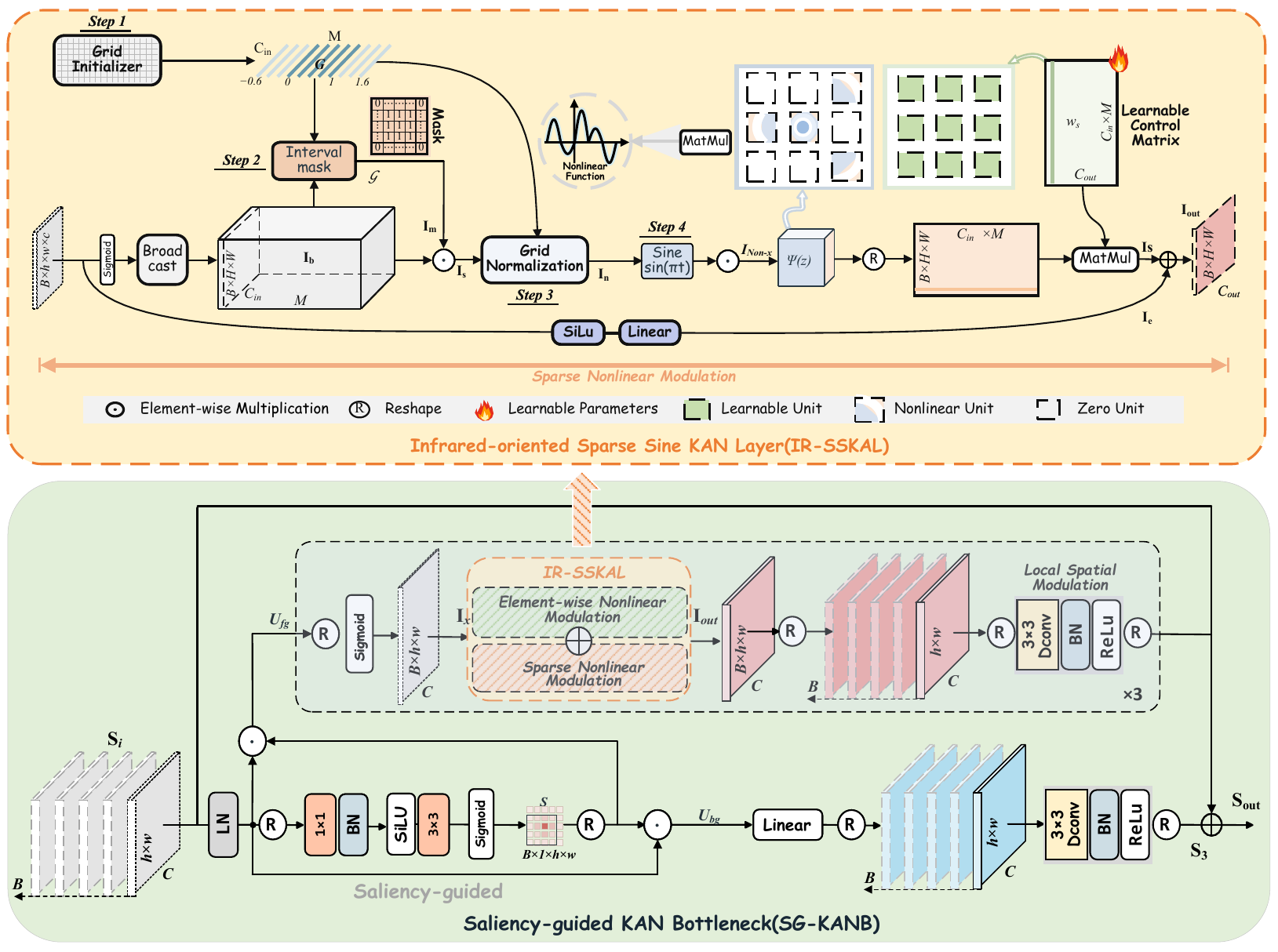}
    \caption{Architecture of the saliency-guided KAN bottleneck (SG-KANB) and its infrared-oriented sparse sine KAN layer (IR-SSKAL).}
    \label{fig:fig5DLCE_attn}
\end{figure*}

While local contrast modeling highlights spatial variations, it provides limited information for distinguishing genuine targets from background structures with similar local responses. Therefore, an axial attention branch is introduced to capture long-range contextual dependencies along the horizontal and vertical directions. Specifically, the normalized feature $\hat{F}_a=\mathrm{LN}_a(F)$ is projected into query, key, and value representations through a $1\times1$ convolution. Instead of constructing a full two-dimensional attention matrix, we independently compute attention along the height and width dimensions:
\begin{equation}
\begin{aligned}
A_h &= \mathrm{Softmax}\left(
\frac{Q_hK_h^{\top}}{\sqrt{d}}
\right)V_h,\\
A_w &= \mathrm{Softmax}\left(
\frac{Q_wK_w^{\top}}{\sqrt{d}}
\right)V_w,
\end{aligned}
\label{eq:dlce_axial}
\end{equation}
where $Q_h$, $K_h$, and $V_h$ are organized along the height dimension, while $Q_w$, $K_w$, and $V_w$ are organized along the width dimension, and $d$ denotes the feature dimension of each attention head. The two directional responses are reshaped into their original spatial layouts and aggregated through a learnable projection:
\begin{equation}
\mathcal{A}(\hat{F}_a)=
\mathrm{Proj}\left(\frac{A_h+A_w}{2}\right),
\label{eq:dlce_axial_fusion}
\end{equation}
where $\mathrm{Proj}(\cdot)$ represents a $1\times1$ convolutional projection followed by dropout. By decomposing spatial attention into two directional operations, the proposed module captures contextual dependencies along both spatial axes without explicitly constructing the full pairwise attention matrix over all spatial positions.

Finally, the local contrast and axial contextual representations are integrated through a learnable residual fusion mechanism:
\begin{equation}
F'=F+\alpha\mathcal{A}(\mathrm{LN}_a(F))
+\beta\mathcal{C}(\mathrm{LN}_c(F)),
\label{eq:dlce_residual}
\end{equation}
where $\alpha$ and $\beta$ are learnable scalar parameters initialized to $0.5$. An additional feed-forward network (FFN) further refines the fused representation:
\begin{equation}
F_{\mathrm{out}}=
F'+\mathrm{FFN}\left(\mathrm{LN}_f(F')\right).
\label{eq:dlce_output}
\end{equation}
The fused representation combines local discriminative cues with axial context, providing enhanced features for subsequent saliency-conditioned learning.

\subsection{Saliency-Guided KAN Bottleneck}
\label{sec:sgkanb}














As illustrated in Fig. \ref{fig:fig5DLCE_attn}, SG-KANB introduces saliency-conditioned input modulation into complementary nonlinear KAN and lightweight background pathways. Unlike output-level feature weighting, the proposed design modulates features before transformation and regulates saliency learning through asymmetric gradient feedback.


Given an input token sequence $\mathbf{X}\in\mathbb{R}^{B\times N\times C}$, where $N=H \times W$ denotes the number of spatial tokens and $C$ is the channel dimension, SG-KANB first applies layer normalization to obtain $\hat{\mathbf{X}}=\mathrm{LN}(\mathbf{X})$. The normalized tokens are reshaped into a two-dimensional feature map $\hat{\mathbf{F}}\in\mathbb{R}^{B\times C\times H\times W}$ for saliency estimation. A lightweight prediction head consisting of a $1\times1$ convolution, batch normalization, a SiLU activation, and a $3\times3$ convolution is employed to generate spatially varying target-relevance weights:
\begin{equation}
\begin{aligned}
\mathbf{S}=\sigma\Big(
\mathrm{Conv}_{3\times3}\big(
\mathrm{SiLU}(
\mathrm{BN}(
\mathrm{Conv}_{1\times1}(\hat{\mathbf{F}})
))
\big)\Big),
\end{aligned}
\label{eq:sgkan_saliency}
\end{equation}
where $\sigma(\cdot)$ denotes the sigmoid function and $\mathbf{S}\in(0,1)^{B\times1\times H\times W}$. The predicted saliency map is then flattened into $\mathbf{s}\in(0,1)^{B\times N\times1}$ to align with the input token sequence. Each weight reflects the estimated target relevance of a spatial location and is shared across its feature channels. Notably, these weights are learned implicitly through the final detection objective without requiring additional saliency annotations. Therefore, $\mathbf{S}$ serves as a task-driven conditioning signal rather than an explicitly supervised target mask.

Based on the estimated saliency, SG-KANB performs complementary input modulation before applying the corresponding feature mappings. Specifically, the normalized tokens are decomposed into a target-oriented representation and a background-oriented representation:
\begin{equation}
\begin{aligned}
\mathbf{X}_{\mathrm{t}}
&=\hat{\mathbf{X}}\odot\mathbf{s},\\
\mathbf{X}_{\mathrm{b}}
&=\hat{\mathbf{X}}\odot
\left(1-\mathrm{SG}(\mathbf{s})\right),
\end{aligned}
\label{eq:sgkan_routing}
\end{equation}
where $\odot$ denotes element-wise multiplication with broadcasting along the channel dimension, and $\mathrm{SG}(\cdot)$ represents the stop-gradient operator, which preserves its input values during forward propagation while blocking the corresponding gradient during backpropagation. In this formulation, spatial locations with higher predicted target relevance provide stronger inputs to the nonlinear pathway, whereas locations with lower relevance contribute more prominently to the background pathway. Unlike hard region selection, both pathways retain spatial information through continuous weighting, which avoids relying on a potentially unreliable binary separation between weak targets and background clutter.

The two modulated representations are subsequently processed by distinct mapping functions:
\begin{equation}
\begin{aligned}
\mathbf{Z}_{\mathrm{t}}
&=\mathcal{K}(\mathbf{X}_{\mathrm{t}}),\\
\mathbf{Z}_{\mathrm{b}}
&=\mathcal{B}(\mathbf{X}_{\mathrm{b}}),\\
\mathbf{Z}
&=\mathbf{Z}_{\mathrm{t}}+\mathbf{Z}_{\mathrm{b}},
\end{aligned}
\label{eq:sgkan_dualpath}
\end{equation}
where $\mathcal{K}(\cdot)$ and $\mathcal{B}(\cdot)$ denote the nonlinear KAN pathway and the lightweight background pathway, respectively. The nonlinear pathway consists of three successive IR-SSKAL mappings followed by local spatial modulation, whereas the background pathway uses a linear projection followed by depthwise convolution and normalization. In general, $\mathcal{K}(s\odot X)\neq s\odot\mathcal{K}(X)$, indicating that input conditioning influences the formation of nonlinear representations rather than merely reweighting their outputs.


Beyond forward feature modulation, we further introduce asymmetric gradient feedback to regulate the learning of the saliency conditioning signal. When the same saliency prediction controls both pathways, gradients from target-oriented nonlinear modeling and background-oriented feature processing can jointly influence the saliency estimator. To differentiate their contributions, the stop-gradient operator is applied exclusively to the saliency weights used by the background pathway, as formulated in Eq.~\eqref{eq:sgkan_routing}. Consequently, the background pathway retains its saliency-dependent forward modulation, but its direct gradient contribution to the saliency estimator through the gating weights is removed. In contrast, the nonlinear KAN pathway remains differentiable with respect to the saliency weights. More specifically, when the normalized feature $\hat{\mathbf{X}}$ is held fixed, the direct gradient with respect to the conditioning weight at spatial position $i$ satisfies
\begin{equation}
\begin{aligned}
\left.
\frac{\partial\mathcal{L}}
{\partial s_i}
\right|_{\mathrm{t}}
&=
\sum_{c=1}^{C}
\hat{X}_{i,c}
\frac{\partial\mathcal{L}}
{\partial X_{\mathrm{t},i,c}},\\
\left.
\frac{\partial\mathcal{L}}
{\partial s_i}
\right|_{\mathrm{b}}
&=0,
\end{aligned}
\label{eq:sgkan_gradient}
\end{equation}
where $\mathcal{L}$ denotes the detection loss. This asymmetric design enables the saliency estimator to receive direct gating-related gradients from the nonlinear pathway while preventing the background pathway from directly updating the same conditioning weights through its complementary gate. Importantly, The stop-gradient operation removes the direct gradient feedback from the background gate to the saliency estimator while retaining its forward modulation. Both pathways and their shared input features remain trainable, as the operation blocks only the gradient associated with the background gating weights.

Finally, the outputs of the two pathways are integrated into the original token representation through a residual connection:
\begin{equation}
\mathbf{X}_{\mathrm{out}}
=
\mathbf{X}+
\mathrm{DropPath}\left(
\mathcal{K}(\mathbf{X}_{\mathrm{t}})
+
\mathcal{B}(\mathbf{X}_{\mathrm{b}})
\right),
\label{eq:sgkan_output}
\end{equation}
where $\mathrm{DropPath}(\cdot)$ denotes stochastic depth and reduces to an identity operation when disabled. The residual connection preserves the original features while incorporating the complementary representations learned by the two pathways. Within SG-KAN, two SG-KANB modules are deployed at different spatial resolutions, each independently estimating its own saliency conditioning weights. This formulation jointly combines saliency-conditioned input modulation with asymmetric gradient feedback, enabling target-related nonlinear representation learning while maintaining complementary background context. Moreover, the conditioning mechanism operates through soft feature modulation rather than hard token selection; therefore, it does not require explicitly skipping KAN computations at background locations.

\subsection{Bounded-Domain Sparse Sine KAN Mapping}
\label{sec:ir_sskal}







The effectiveness of saliency-conditioned nonlinear representation learning depends not only on how target-related features are selected, but also on how these features are represented within the KAN pathway. Conventional KAN formulations employ learnable univariate functions to construct flexible nonlinear mappings, while SP-KAN further introduces sparse sine-based representations for infrared small target detection~\cite{yuan2026spkan}. Building upon this formulation, as shown in Fig. \ref{fig:fig5DLCE_attn}, we adopt an infrared-adapted Sparse Sine KAN Layer (IR-SSKAL) that aligns the numerical range of intermediate features with the underlying function grid. Rather than introducing a new basis function family, the proposed adaptation focuses on maintaining consistent input domains across successive KAN transformations. Specifically, given an intermediate feature vector $\mathbf{u}\in\mathbb{R}^{C_{\mathrm{in}}}$, we apply a sigmoid transformation before each IR-SSKAL:
\begin{equation}
\mathbf{z}=\sigma(\mathbf{u}),
\qquad z_i\in(0,1),
\label{eq:ir_domain}
\end{equation}
where $\sigma(\cdot)$ denotes the element-wise sigmoid function. Accordingly, the base grid range is configured as $[0,1]$, ensuring that the principal function intervals are aligned with the transformed feature domain. This design constrains the numerical range of the features entering the sine-based mappings, rather than explicitly fitting the grayscale distribution of the original infrared image.

Following the sparse sine formulation in SP-KAN, IR-SSKAL employs localized piecewise sine functions to construct nonlinear feature mappings. Given an ordered set of grid points $\{g_j\}$, the basis function associated with the $j$-th interval is defined as
\begin{equation}
\psi_j(z)=
\begin{cases}
\displaystyle
\sin\left(
\pi\frac{z-g_j}{g_{j+1}-g_j}
\right),
& g_j\leq z<g_{j+1},\\[6pt]
0, & \mathrm{otherwise},
\end{cases}
\label{eq:ir_sine_basis}
\end{equation}
where $g_j$ and $g_{j+1}$ denote adjacent grid points. Each basis function has compact support over its corresponding interval, allowing the nonlinear representation to be constructed from localized responses. In our implementation, the base interval $[0,1]$ is uniformly divided into $K=5$ segments, with a grid spacing of $\Delta=1/K$. Following the underlying SPKAL implementation, an additional $r=3$ intervals are included on each side of the base range, resulting in $K+2r$ basis intervals in total. The grid points are therefore given by
\begin{equation}
g_j=(j-r)\Delta,
\qquad j=0,\ldots,K+2r.
\label{eq:ir_grid}
\end{equation}
Since the input features are constrained to $(0,1)$, the effective basis responses are concentrated within the five principal intervals, while the extended grid points remain outside the transformed input domain.

For an input vector $\mathbf{z}\in(0,1)^{C_{\mathrm{in}}}$, the output of an IR-SSKAL is computed by combining a base activation mapping with the weighted sparse sine expansion:
\begin{equation}
\begin{aligned}
y_o ={}&
\sum_{i=1}^{C_{\mathrm{in}}}
W^{\mathrm{base}}_{o,i}
\mathrm{SiLU}(z_i)+
\sum_{i=1}^{C_{\mathrm{in}}}
\sum_{j=0}^{K+2r-1}
\widetilde{W}^{\mathrm{sine}}_{o,i,j}
\psi_j(z_i),
\end{aligned}
\label{eq:ir_mapping}
\end{equation}
where $W^{\mathrm{base}}$ denotes the learnable weights of the base mapping, and $\widetilde{W}^{\mathrm{sine}}$ represents the learnable sine coefficients with channel-wise scaling. The first term provides a base nonlinear transformation, while the second introduces localized function responses through the piecewise sine representation. Their combination preserves the functional parameterization of SPKAL while adapting its input domain to the feature distribution used in SG-KAN.

Within SG-KANB, three IR-SSKAL mappings are sequentially employed in the nonlinear pathway, each followed by depthwise convolution, batch normalization, and a ReLU activation. Denoting the target-oriented features from Eq.~\eqref{eq:sgkan_routing} as $\mathbf{U}^{(0)}=\mathbf{X}_{\mathrm{t}}$, the nonlinear pathway can be expressed as
\begin{equation}
\mathbf{U}^{(l)}=
\mathcal{D}_l\left(
\Phi_l\left(
\sigma(\mathbf{U}^{(l-1)})
\right)\right),
\quad l=1,2,3,
\label{eq:ir_progressive}
\end{equation}
where $\Phi_l(\cdot)$ denotes the $l$-th sparse sine KAN mapping, and $\mathcal{D}_l(\cdot)$ represents the corresponding depthwise convolution, batch normalization, and activation operations, with the necessary token-to-spatial reshaping. The final representation $\mathbf{U}^{(3)}$ constitutes the output of the nonlinear KAN pathway, which is subsequently integrated with the lightweight background pathway as described in Section~\ref{sec:sgkanb}. By applying the bounded-domain transformation before each KAN mapping, the nonlinear pathway maintains a consistent input range throughout successive feature transformations. Together with the saliency-conditioned input modulation in SG-KANB, this design provides a domain-aligned implementation of nonlinear function modeling for sparse target-related features.

\subsection{Training and Inference}
\label{sec:training}





To facilitate effective feature learning across different decoding stages, SG-KAN adopts a deep supervision strategy with six prediction outputs, including four auxiliary predictions, one fused auxiliary prediction, and the final detection output. Each prediction is supervised by the ground-truth mask using binary cross-entropy (BCE) loss. The fused auxiliary prediction is obtained by concatenating the five prediction logits, followed by a $1\times1$ convolution and sigmoid activation. The overall training objective is formulated as
\begin{equation}
\mathcal{L}_{\mathrm{det}}
=
\sum_{j=1}^{6}
\mathrm{BCE}(\hat{M}_j,M),
\label{eq:training_loss}
\end{equation}
where $\hat{M}_j$ denotes the $j$-th predicted probability map and $M$ represents the ground-truth target mask. Notably, the saliency weights in SG-KANB are implicitly optimized through the detection objective, without requiring additional saliency annotations or routing-specific losses. During inference, only the final prediction is retained to generate the pixel-wise detection map, while the auxiliary outputs are discarded.

%% file: contents/6-experiment.tex

\section{Experiments} \label{sec:experiment}



\subsection{Experimental Settings} \label{subsec:setting}

\subsubsection{\textbf{Datasets}}

We evaluate SG-KAN on four IRSTD benchmarks: SIRST V1~\cite{dai2021asymmetric}, NUDT-SIRST~\cite{li2022dense}, IRSTD-1K~\cite{zhang2022isnet}, and SIRST3~\cite{ying2023mapping}, containing 427, 1,327, 1,001, and 2,755 images, respectively. Among them, SIRST3 integrates the other three datasets to provide a more comprehensive benchmark covering diverse background scenes and target characteristics. For fair comparison with existing methods, we follow the data partitioning protocols adopted in SP-KAN. Specifically, SIRST V1 and NUDT-SIRST are divided into training and testing sets at a ratio of 5:5, while IRSTD-1K adopts an 8:2 split. For SIRST3, 1,676 images are used for training and the remaining 1,079 images for testing.

\subsubsection{\textbf{Implementation Details}}
\label{subsec:implementation}

The proposed SG-KAN employs a five-stage U-shaped encoder--decoder architecture with a base channel width of 16 and feature dimensions of [16, 32, 64, 128, 256]. The DLCE-Attn modules adopt [1, 1, 2, 4, 4] attention heads across the five encoding stages. Two SG-KANB modules are deployed at the encoder--decoder transition, each comprising a saliency estimation head and complementary nonlinear and lightweight background pathways. The nonlinear pathway contains three IR-SSKAL mappings with a grid size of 5 and a fixed grid range of [0, 1].

During training, the input patch size is set to $512\times512$, and convolutional and linear layers are initialized using Kaiming initialization. 
SG-KAN is trained for 1,000 epochs using Adam with a batch size of 8 and a cosine-annealed learning rate from $10^{-3}$ to $10^{-5}$.
Six prediction outputs are jointly optimized using equally weighted binary cross-entropy (BCE) losses, without additional supervision for the saliency estimation heads. During inference, only the final prediction is retained, with a fixed binarization threshold of 0.5. All experiments are implemented in PyTorch and conducted on an NVIDIA GeForce RTX 4090 GPU.

\subsubsection{\textbf{Evaluation Metrics}}
\label{subsubsec:metrics}

We evaluate SG-KAN using four widely adopted metrics: intersection over union (IoU), F1-score ($F_1$), probability of detection ($P_d$), and false alarm rate ($F_a$). IoU and $F_1$ measure pixel-level segmentation accuracy, whereas $P_d$ evaluates target-level detection reliability and $F_a$ quantifies pixel-level false alarms. Specifically, IoU is computed by aggregating pixel counts over the entire test set, while $F_1$ is averaged across individual images.

\textbf{1) Intersection over Union (IoU):}
The dataset-level IoU is calculated as:
\begin{equation}
\mathrm{IoU} =
\frac{\sum_{i=1}^{N}\mathrm{TP}_i}
{\sum_{i=1}^{N}(G_i+P_i-\mathrm{TP}_i)},
\label{eq:iou}
\end{equation}
where $N$ represents the number of test images, and $G_i$, $P_i$, and $\mathrm{TP}_i$ denote the numbers of ground-truth positive pixels, predicted positive pixels, and correctly predicted positive pixels in the $i$-th image, respectively.

\textbf{2) F1-score ($F_1$):}
The $F_1$-score provide a comprehensive evaluation of segmentation performance:
\begin{equation}
F_1 =
\frac{2\,\mathrm{Precision}\cdot\mathrm{Recall}}
{\mathrm{Precision}+\mathrm{Recall}}.
\label{eq:f1}
\end{equation}

\textbf{3) Probability of Detection ($P_d$):}
$P_d$ measures the proportion of ground-truth targets successfully localized by the detector:
\begin{equation}
P_d = \frac{N_{\mathrm{det}}}{N_{\mathrm{gt}}},
\label{eq:pd}
\end{equation}
where $N_{\mathrm{det}}$ and $N_{\mathrm{gt}}$ represent the numbers of correctly detected targets and all annotated targets, respectively. A target is regarded as successfully detected when the Euclidean distance between the predicted and ground-truth centroids is less than 3 pixels.

\textbf{4) False Alarm Rate ($F_a$):}
$F_a$ evaluates the extent of erroneous target responses in background regions and is formulated as
\begin{equation}
F_a = \frac{N_{\mathrm{false}}}{N_{\mathrm{pixels}}},
\label{eq:fa}
\end{equation}
where $N_{\mathrm{false}}$ denotes the total number of pixels belonging to falsely detected target candidates, and $N_{\mathrm{pixels}}$ is the total number of evaluated image pixels. Unmatched predicted target candidates are considered false alarms according to the predefined centroid-distance criterion.

\textbf{5) ROC and AUC:}
Receiver operating characteristic (ROC) curves are employed to examine the trade-off between detection sensitivity and false alarms under different decision thresholds. The corresponding area under the curve (AUC) summarizes the overall detection performance across these operating points, with higher values indicating a more favorable detection-false-alarm trade-off.

Furthermore, model parameters (Params) and floating-point operations (FLOPs) are reported to assess computational complexity, which are evaluated using an input resolution of $512\times512$ under consistent hardware settings.

\subsubsection{\textbf{Comparison Methods and Configuration Settings}}
\label{subsec:implementation2}

To comprehensively evaluate the effectiveness of SG-KAN, we compare it with 22 representative single-frame infrared small target detection methods on SIRST V1, NUDT-SIRST, IRSTD-1K, and SIRST3. These methods are categorized into two groups:
(i) eight traditional model-driven methods, including Top-Hat~\cite{bai2010analysis}, IPI~\cite{gao2013infrared}, RIPT~\cite{dai2017reweighted}, NRAM~\cite{zhang2018infrared}, PSTNN~\cite{zhang2019infrared}, TLLCM~\cite{han2020trilayer}, WSLCM~\cite{han2021weighted}, and SRWS~\cite{zhang2021srws};
and (ii) fourteen deep learning-based methods, including ACM~\cite{dai2021asymmetric}, ALCNet~\cite{dai2021attentional}, RDIAN~\cite{sun2023receptive}, ISTDU-Net~\cite{hou2022istdu}, MTU-Net~\cite{wu2023mtu}, IAANet~\cite{wang2022interior}, DNANet~\cite{li2022dense}, AGPCNet~\cite{zhang2023attention}, UIU-Net~\cite{wu2022uiu}, SCTransNet~\cite{yuan2024sctransnet}, MSHNet~\cite{liu2024mshnet}, L$^2$SKNet~\cite{wu2025l2sknet}, DFINet~\cite{wu2026dfinet}, and SP-KAN~\cite{yuan2026spkan}. The comparisons follow the established dataset partitions and evaluation protocols, with the original parameter settings retained for traditional methods and a fixed threshold of 0.5 applied to the prediction maps of deep learning-based methods, the key hyperparameter configuration are shown on Tab.~\ref{tab:baseline_config_merged}.

\subsection{Comparison with State-of-the-Arts Methods} \label{subsec:sota}







\begin{table}
\centering
\caption{Core configurations of compared IRSTD methods.}
\label{tab:baseline_config_merged}

\footnotesize
\setlength{\tabcolsep}{0.1cm}
\renewcommand{\arraystretch}{1.1}

\resizebox{\columnwidth}{!}{%
\begin{tabular}{ll}
\toprule[1pt]
Methods(\textit{Source \& Year}) & Key parameter configurations \\ \hline

\multicolumn{2}{l}{\textit{Morphological and Local Contrast Methods (Unsupervised)}} \\ \hline
Top-Hat \cite{bai2010analysis}\textit{PR'2010} & Multi-scale morphological filtering. \\
TLLCM \cite{han2020trilayer}\textit{GRSL'2020} & Scales [5, 7, 9]; $\lambda=0.5$. \\
WSLCM \cite{han2021weighted}\textit{GRSL'2021} & Weighted local contrast. \\ \hline

\multicolumn{2}{l}{\textit{Low-rank and Sparse Decomposition Methods (Unsupervised)}} \\ \hline
IPI \cite{gao2013infrared}\textit{TIP'2013} & Patch 50; stride 10; low-rank/sparse. \\
RIPT \cite{dai2017reweighted}\textit{JSTARS'2017} & Patch 50; stride 10; tensor recovery. \\
NRAM \cite{zhang2018infrared}\textit{RS'2018} & Nonconvex rank; $\ell_{2,1}$ norm. \\
PSTNN \cite{zhang2019infrared}\textit{RS'2019} & Patch 40; stride 40; partial-sum TNN. \\
SRWS \cite{zhang2021srws}\textit{NEU'2021} & Weighted sparse recovery; ADMM. \\ \hline

\multicolumn{2}{l}{\textit{Deep Learning Methods (Supervised)}} \\ \hline
ACM \cite{dai2021asymmetric}\textit{WACV'2021} & FPN; blocks [4, 4, 4]; asymmetric fusion. \\
ALCNet \cite{dai2021attentional}\textit{TGRS'2021} & FPN; MLC; BLAM. \\
ISTDU-Net \cite{hou2022istdu}\textit{GRSL'2022} & U-Net; modulated skip connections. \\
IAANet \cite{wang2022interior}\textit{TGRS'2022} & Coarse-to-fine; interior attention. \\
RDIAN \cite{sun2023receptive}\textit{TGRS'2023} & Kernels [1, 3, 5, 7]; CBAM. \\
MTU-Net \cite{wu2023mtu}\textit{TGRS'2023} & CNN--ViT; MVTM; FocalIoU. \\
DNANet \cite{li2022dense}\textit{TIP'2023} & ResNet-18; DNIM; attention. \\
AGPCNet \cite{zhang2023attention}\textit{TAES'2023} & ResNet-18; AGCB; CPM. \\
UIU-Net \cite{wu2022uiu}\textit{TIP'2023} & Nested U-Net; RSU; RM-DS. \\
SCTransNet \cite{yuan2024sctransnet}\textit{TGRS'2024} & Width 32; SSCA; CFN. \\
MSHNet \cite{liu2024mshnet}\textit{CVPR'2024} & U-Net; multi-scale prediction. \\
L$^2$SKNet \cite{wu2025l2sknet}\textit{TGRS'2025} & LLSKM; dilated contrast. \\
DFINet \cite{wu2026dfinet}\textit{PR'2026} & Dynamic feedback; DFFFM; DSFM. \\
SP-KAN \cite{yuan2026spkan}\textit{ISPRS JPRS'2026} & CViT; PCM; 3 SPKAL; grid 12. \\ \hline

\rowcolor[rgb]{0.9,0.9,0.9}
$\star$ \textbf{SG-KAN (Ours)}
& \shortstack[l]{U-Net; DLCE-Attn; 2 SG-KANB;\\
IR-SSKAL; grid 5.} \\

\bottomrule[1pt]
\end{tabular}%
}

\end{table}

\begin{table*}[t]
\centering
\caption{Comparison with state-of-the-art single-frame IRSTD methods on SIRST V1, NUDT-SIRST, IRSTD-1K, and SIRST3. IoU, $F_1$, and $P_d$ are in \%, while $F_a$ is in $10^{-6}$. Best and second-best results across all compared methods are highlighted in red and blue, respectively; tied best results share the same color.}
\label{tab:full_comparison}
\resizebox{1.0\linewidth}{!}{%
\begin{tabular}{l|cccc|cccc|cccc|cccc}
\toprule
\multirow{2}{*}{Methods} & \multicolumn{4}{c}{SIRST V1} & \multicolumn{4}{c}{NUDT-SIRST} & \multicolumn{4}{c}{IRSTD-1K} & \multicolumn{4}{c}{SIRST3} \\
\cmidrule(lr){2-5} \cmidrule(lr){6-9} \cmidrule(lr){10-13} \cmidrule(lr){14-17}
& IoU$\uparrow$ & $F_1\uparrow$ & $P_d\uparrow$ & $F_a\downarrow$ & IoU$\uparrow$ & $F_1\uparrow$ & $P_d\uparrow$ & $F_a\downarrow$ & IoU$\uparrow$ & $F_1\uparrow$ & $P_d\uparrow$ & $F_a\downarrow$ & IoU$\uparrow$ & $F_1\uparrow$ & $P_d\uparrow$ & $F_a\downarrow$ \\
\midrule
\multicolumn{17}{l}{\textit{Traditional model-driven methods}} \\
\midrule
Top-Hat \cite{bai2010analysis} & 7.143 & 14.63 & 79.84 & 1012 & 20.72 & 33.52 & 78.41 & 166.7 & 10.06 & 16.02 & 75.11 & 1432 & 12.64 & 21.39 & 77.79 & 870.6 \\
IPI \cite{gao2013infrared} & 25.67 & 43.65 & 84.63 & 16.67 & 17.76 & 26.94 & 74.49 & 41.23 & 27.92 & 35.68 & 81.37 & 16.18 & 23.78 & 35.42 & 80.16 & 24.69 \\
RIPT \cite{dai2017reweighted} & 16.79 & 20.69 & 69.76 & 59.33 & 29.44 & 38.12 & 91.85 & 344.3 & 14.11 & 26.69 & 77.55 & 28.31 & 19.90 & 25.16 & 75.95 & 218.6 \\
NRAM \cite{zhang2018infrared} & 15.25 & 20.34 & 70.68 & 16.93 & 6.93 & 12.51 & 56.40 & 19.27 & 15.25 & 17.84 & 69.85 & 46.28 & 13.01 & 17.47 & 67.05 & 39.80 \\
PSTNN \cite{zhang2019infrared} & 30.30 & 39.16 & 72.80 & 48.99 & 14.85 & 35.63 & 66.13 & 44.17 & 24.57 & 37.18 & 71.99 & 35.26 & 23.24 & 37.32 & 70.31 & 42.81 \\
TLLCM \cite{han2020trilayer} & 1.029 & 4.995 & 79.09 & 5899 & 2.176 & 7.225 & 62.01 & 1608 & 3.311 & 2.186 & 77.39 & 6738 & 2.17 & 4.80 & 72.83 & 4748 \\
WSLCM \cite{han2021weighted} & 1.158 & 4.812 & 77.95 & 5446 & 2.283 & 5.987 & 56.82 & 1309 & 3.452 & 2.125 & 72.44 & 6619 & 2.30 & 4.31 & 69.07 & 4458 \\
SRWS \cite{zhang2021srws} & 36.58 & 40.02 & 80.22 & 55.32 & 40.31 & 46.10 & 92.36 & 38.96 & 31.74 & 38.38 & 78.85 & 29.01 & 35.44 & 42.22 & 82.87 & 37.80 \\
\midrule
\multicolumn{17}{l}{\textit{Deep learning-based methods}} \\
\midrule
ACM \cite{dai2021asymmetric} & 68.93 & 80.87 & 91.63 & 15.23 & 61.12 & 75.87 & 93.12 & 55.22 & 59.23 & 74.38 & 93.27 & 65.28 & 61.43 & 77.04 & 94.80 & 64.50 \\
ALCNet \cite{dai2021attentional} & 70.83 & 82.92 & 94.30 & 36.15 & 64.74 & 78.59 & 94.18 & 34.61 & 60.60 & 75.47 & 92.98 & 58.80 & 63.26 & 78.99 & 94.98 & 58.74 \\
ISTDU-Net \cite{hou2022istdu} & 75.52 & 86.06 & 96.58 & 14.54 & 89.55 & 94.49 & 97.67 & 13.44 & 66.36 & 79.58 & 93.60 & 53.10 & 80.12 & 86.71 & 96.74 & 32.18 \\
IAANet \cite{wang2022interior} & 74.22 & 85.02 & 93.53 & 22.70 & 90.22 & 94.88 & 97.26 & 8.32 & 66.25 & 78.34 & 93.15 & 14.20 & 76.90 & 86.41 & 94.65 & 15.07 \\
DNANet \cite{li2022dense} & 75.80 & 86.24 & 95.82 & \cellcolor{red!15}\textbf{8.78} & 88.19 & 93.73 & 98.83 & 9.00 & 65.90 & 79.44 & 90.91 & 12.24 & 80.23 & 88.60 & 96.90 & 15.28 \\
MTU-Net \cite{wu2023mtu} & 74.78 & 85.37 & 93.54 & 22.36 & 74.85 & 84.47 & 93.97 & 46.95 & 66.11 & 79.26 & 93.27 & 36.80 & 71.62 & 83.03 & 94.15 & 12.16 \\
RDIAN \cite{sun2023receptive} & 68.72 & 81.46 & 93.54 & 43.29 & 76.28 & 86.54 & 95.77 & 34.56 & 56.45 & 72.14 & 88.55 & 26.63 & 67.15 & 80.05 & 92.62 & 34.83 \\
UIU-Net \cite{wu2022uiu} & 76.91 & 86.95 & 95.82 & 14.13 & 93.89 & 96.63 & 98.31 & 7.79 & 66.15 & 79.63 & \cellcolor{blue!10}\underline{93.98} & 22.07 & 82.40 & 90.35 & 97.27 & 15.39 \\
AGPCNet \cite{zhang2023attention} & 75.69 & 85.26 & 96.48 & 14.99 & 88.87 & 93.88 & 97.20 & 10.02 & 66.29 & 79.58 & 92.83 & 13.12 & 76.95 & 86.24 & 95.50 & 12.71 \\
SCTransNet \cite{yuan2024sctransnet} & 77.50 & 87.32 & 96.95 & 13.92 & 94.09 & 96.95 & 98.62 & 4.29 & \cellcolor{blue!10}\underline{68.15} & \cellcolor{blue!10}\underline{80.91} & 93.27 & 10.74 & 83.43 & 90.96 & 97.28 & 8.62 \\
MSHNet \cite{liu2024mshnet} & 73.55 & 85.98 & 97.25 & 31.05 & 80.55 & 96.30 & 97.99 & 11.77 & 67.16 & 80.12 & 93.88 & 15.03 & 81.95 & 89.90 & 97.19 & 19.28 \\
L$^2$SKNet \cite{wu2025l2sknet} & 75.43 & 86.88 & 97.07 & 12.20 & 93.58 & 96.67 & 97.57 & 5.33 & 67.81 & 80.81 & 90.24 & 17.46 & 82.80 & 90.55 & 97.04 & 10.46 \\
DFINet \cite{wu2026dfinet} & 76.78 & 87.24 & 97.24 & 14.88 & 93.90 & 96.08 & 98.85 & 5.62 & 67.95 & 80.02 & 92.75 & 20.44 & 82.46 & 90.73 & 97.20 & 12.40 \\
SP-KAN \cite{yuan2026spkan} & \cellcolor{blue!10}\underline{79.15} & \cellcolor{blue!10}\underline{88.36} & \cellcolor{blue!10}\underline{97.72} & 14.82 & \cellcolor{blue!10}\underline{95.24} & \cellcolor{red!15}\textbf{97.56} & \cellcolor{blue!10}\underline{99.36} & \cellcolor{blue!10}\underline{3.17} & 68.02 & \cellcolor{red!15}\textbf{80.96} & 93.27 & \cellcolor{red!15}\textbf{10.12} & \cellcolor{blue!10}\underline{84.20} & \cellcolor{blue!10}\underline{91.42} & \cellcolor{blue!10}\underline{98.14} & \cellcolor{blue!10}\underline{8.01} \\
\midrule
\rowcolor{gray!20} \textbf{SG-KAN (Ours)} & \cellcolor{red!15}\textbf{79.89} & \cellcolor{red!15}\textbf{89.12} & \cellcolor{red!15}\textbf{97.98} & \cellcolor{blue!10}\underline{11.26} & \cellcolor{red!15}\textbf{95.62} & \cellcolor{blue!10}\underline{97.23} & \cellcolor{red!15}\textbf{99.57} & \cellcolor{red!15}\textbf{3.11} & \cellcolor{red!15}\textbf{68.76} & 80.53 & \cellcolor{red!15}\textbf{94.12} & \cellcolor{blue!10}\underline{10.64} & \cellcolor{red!15}\textbf{84.36} & \cellcolor{red!15}\textbf{91.89} & \cellcolor{red!15}\textbf{98.59} & \cellcolor{red!15}\textbf{7.32} \\
\bottomrule
\end{tabular}
}
\end{table*}

\begin{table*}[t]
\centering
\caption{AUC and computational complexity comparison of recent single-frame IRSTD methods (2024-2026). AUC is evaluated under pixel-level false-alarm limits $F_a^p=0.5$ and $1.0$ (in $10^{-6}$). Best and second-best values across all compared methods are marked in red and blue, respectively.}
\label{tab:auc_complexity_merged}
\resizebox{0.85\linewidth}{!}{%
\begin{tabular}{l|cc|cc|cc|cc}
\toprule
\multirow{2}{*}{\textbf{Method}}
& \multicolumn{2}{c|}{\textbf{SIRST V1 (AUC)}}
& \multicolumn{2}{c|}{\textbf{NUDT-SIRST (AUC)}}
& \multicolumn{2}{c|}{\textbf{IRSTD-1K (AUC)}}
& \multicolumn{2}{c}{\textbf{Computational complexity}} \\
\cmidrule(lr){2-3}\cmidrule(lr){4-5}\cmidrule(lr){6-7}\cmidrule(lr){8-9}
& $F_a^p=0.5$ & $F_a^p=1.0$
& $F_a^p=0.5$ & $F_a^p=1.0$
& $F_a^p=0.5$ & $F_a^p=1.0$
& \textbf{Params (M)}$\downarrow$ & \textbf{FLOPs (G)}$\downarrow$ \\
\midrule
SCTransNet \cite{yuan2024sctransnet}
& 0.9539 & 0.9589
& 0.9853 & 0.9863
& 0.9107 & 0.9200
& 11.19 & 10.12 \\
MSHNet \cite{liu2024mshnet}
& 0.8906 & 0.9088
& 0.9416 & 0.9321
& 0.8118 & 0.8426
& \underline{4.066} & 6.112 \\
L$^2$SKNet \cite{wu2025l2sknet}
& 0.9437 & 0.9397
& 0.9664 & 0.9640
& 0.7006 & 0.8298
& \textbf{0.899} & 6.895 \\
DFINet \cite{wu2026dfinet}
& 0.9200 & 0.9138
& 0.9734 & 0.9644
& 0.7457 & 0.8412
& 9.335 & 121.4 \\
SP-KAN \cite{yuan2026spkan}
& \cellcolor{blue!10}\underline{0.9690} & \cellcolor{blue!10}\underline{0.9714}
& \cellcolor{blue!10}\underline{0.9928} & \cellcolor{blue!10}\underline{0.9938}
& \cellcolor{blue!10}\underline{0.9138} & \cellcolor{blue!10}\underline{0.9280}
& 4.400 & \textbf{4.706} \\
\midrule
\rowcolor{gray!20}\textbf{SG-KAN (Ours)}
& \cellcolor{red!15}\textbf{0.9713} & \cellcolor{red!15}\textbf{0.9789}
& \cellcolor{red!15}\textbf{0.9931} & \cellcolor{red!15}\textbf{0.9943}
& \cellcolor{red!15}\textbf{0.9176} & \cellcolor{red!15}\textbf{0.9283}
& 9.853 & \underline{4.983} \\
\bottomrule
\end{tabular}%
}
\end{table*}

\subsubsection{Quantitative Comparison with State-of-the-Art Methods}

\begin{figure*}
    \centering
    \includegraphics[width=1\linewidth]{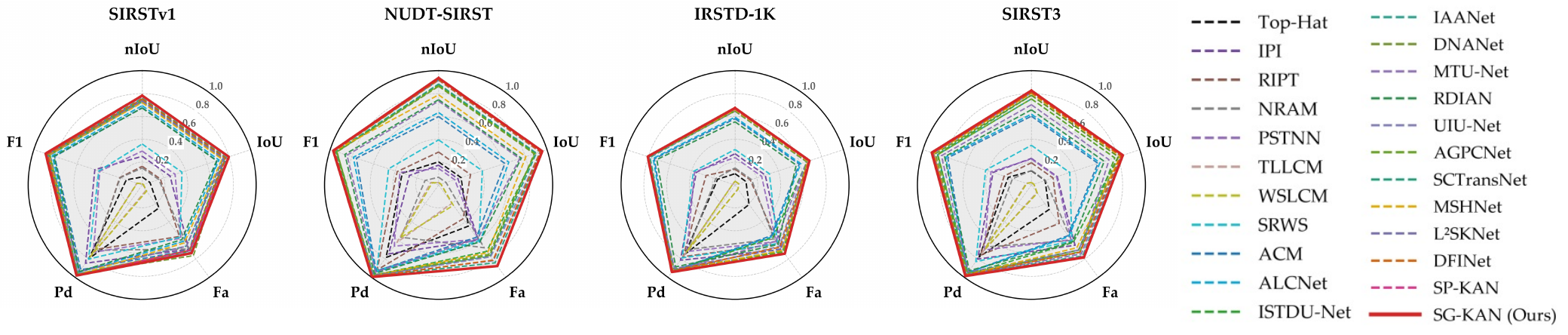}
    \caption{Multi-metric radar comparison of the proposed SG-KAN and representative IRSTD methods on SIRSTv1, NUDT-SIRST, IRSTD-1K, and SIRST3. The five axes are nIoU, IoU, Pd, F1 (higher is better) and Fa (lower is better). For a unified visualization, IoU/F1/Pd/nIoU are normalized by 100, while Fa is plotted on an inverted logarithmic scale ($10^{-4}$).}
    \label{fig:radar}
\end{figure*}

\textbf{1) Detection Performance across Four Benchmarks.}
Table~\ref{tab:full_comparison} compares SG-KAN with 22 representative single-frame IRSTD methods on four datasets. As shown in Fig.~\ref{fig:radar}, compared with traditional model-driven approaches, deep learning methods generally achieve higher detection accuracy, while recent models such as SCTransNet and SP-KAN provide strong baselines. SG-KAN obtains IoU scores of 79.89\%, 95.62\%, 68.76\%, and 84.36\% on the four datasets, respectively, improving over SP-KAN by 0.74, 0.38, 0.74, and 0.16 percentage points. SG-KAN also achieves detection probabilities of 97.98\%, 99.57\%, 94.12\%, and 98.59\%, the highest among the compared methods on all four benchmarks. Regarding false alarms, SG-KAN attains the lowest $F_a$ on NUDT-SIRST ($3.11\times10^{-6}$) and SIRST3 ($7.32\times10^{-6}$), and the second-lowest on SIRST V1 ($11.26\times10^{-6}$) and IRSTD-1K ($10.64\times10^{-6}$). Notably, the improvement on IRSTD-1K is accompanied by a slightly higher false-alarm rate than SP-KAN ($10.12\times10^{-6}$), indicating that the gains are not uniform across all metrics. Overall, these results support the effectiveness of saliency-conditioned feature learning, although the relatively small IoU gains on NUDT-SIRST and SIRST3 warrant a measured interpretation.

\begin{figure*}
    \centering
    \includegraphics[width=1.0\linewidth]{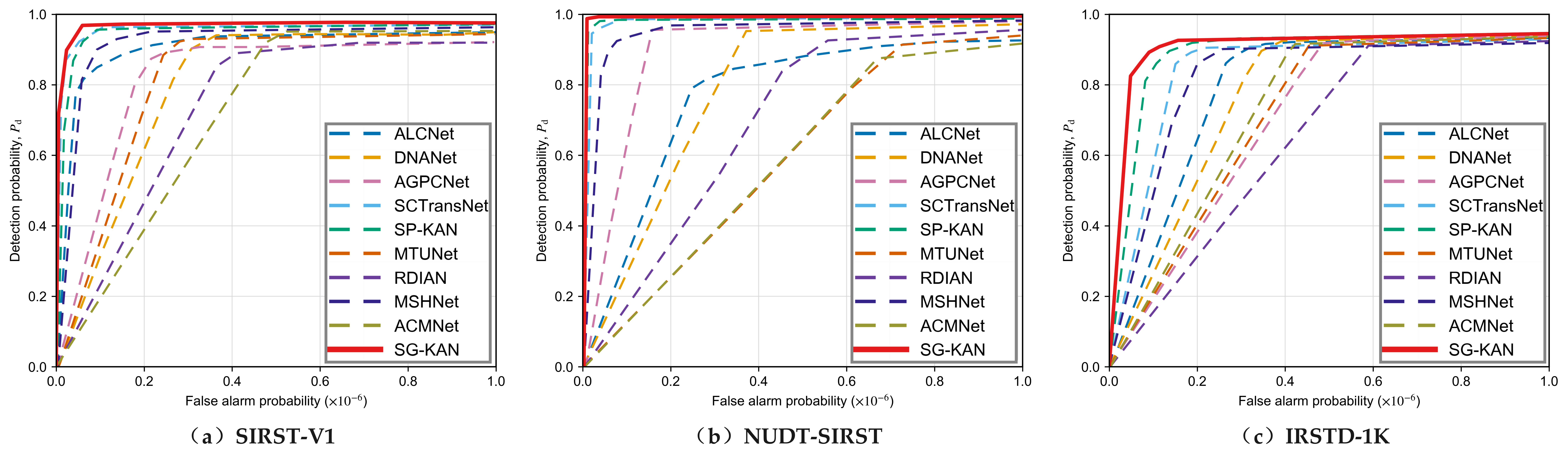}
    \caption{ROC curves of representative IRSTD methods on SIRST V1, NUDT-SIRST, and IRSTD-1K. Curves closer to the upper-left corner indicate a more favorable detection--false-alarm trade-off.}
    \label{fig:roc}
\end{figure*}

\textbf{2) ROC, AUC, and Computational Efficiency.}
We further investigate detection performance across decision thresholds using the ROC curves in Fig.~\ref{fig:roc}. Table~\ref{tab:auc_complexity_merged} reports AUC values under pixel-level false-alarm limits of $F_a^p=0.5\times10^{-6}$ and $1.0\times10^{-6}$. Under the stricter limit, SG-KAN achieves AUC scores of 0.9713, 0.9931, and 0.9176 on SIRST V1, NUDT-SIRST, and IRSTD-1K, respectively, compared with 0.9690, 0.9928, and 0.9138 for SP-KAN. Under the relaxed limit, the corresponding scores are 0.9789, 0.9943, and 0.9283, exceeding SP-KAN by 0.0075, 0.0005, and 0.0003, respectively. These results indicate modest but consistent gains in threshold-swept detection performance across the three benchmarks. In terms of model complexity, SG-KAN contains 9.853M parameters and requires 4.983G FLOPs at a $512\times512$ input resolution, compared with 4.400M parameters and 4.706G FLOPs for SP-KAN. Thus, the proposed saliency-conditioned dual-path design increases model capacity while introducing a relatively small increase in reported FLOPs. Its computational cost remains below that of SCTransNet (10.12G FLOPs) and DFINet (121.4G FLOPs) under the reported settings, highlighting the accuracy--complexity trade-off rather than a reduction in parameter count.

\subsection{Qualitative Visualization and Evaluation}
\label{subsec:qualitative}

\begin{figure*}
    \centering
    \includegraphics[width=1.0\linewidth]{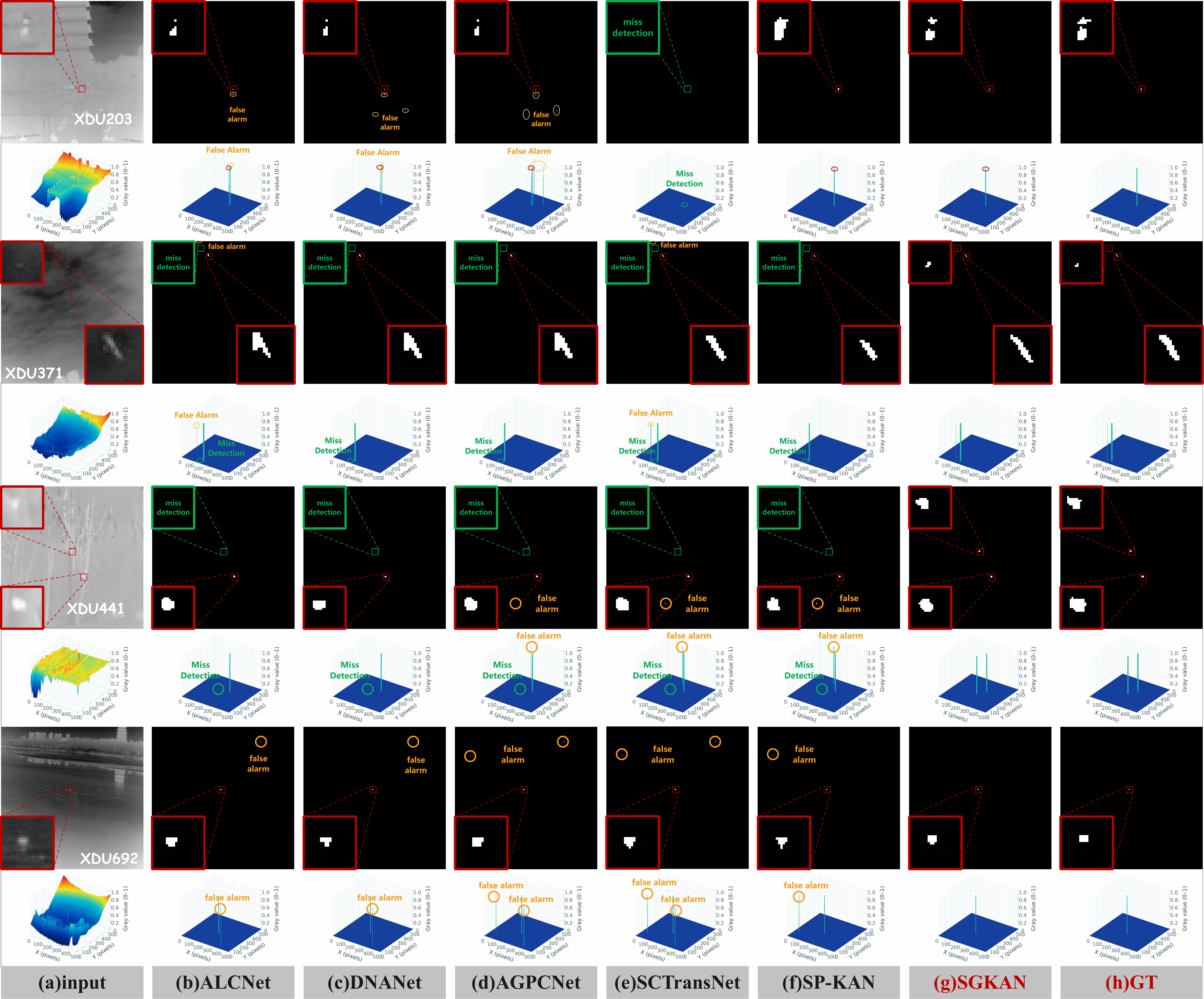}
    \caption{Qualitative comparison of representative IRSTD methods on four infrared scenes. \textcolor{red}{Red} boxes and zoomed-in regions highlight target details, while the 3D response maps below show the detection results. False alarms are labeled in \textcolor{orange}{orange}, and missed detections are labeled in \textcolor{green}{green}.}
    \label{fig:fig9datu}
\end{figure*}

\textbf{1) Detection under Complex Backgrounds.}
As shown in Fig.~\ref{fig:fig9datu}, bright cloud boundaries, vegetation, and structural edges frequently generate responses resembling genuine infrared targets. Traditional methods, such as TLLCM and SRWS, tend to produce scattered false alarms, while several learning-based approaches still exhibit spurious activations around high-contrast background structures. In contrast, SG-KAN produces cleaner detection maps while preserving genuine target responses. 

\textbf{2) Weak Target Detection and Structure Preservation.}
Fig.~\ref{fig:fig9datu} presents challenging cases involving dim targets and limited spatial structures. Existing methods may generate incomplete target masks or miss weak target responses due to insufficient feature discrimination. Although SP-KAN improves nonlinear feature representation, SG-KAN further introduces saliency-conditioned dual-path learning to distinguish target-relevant features from background-dominant information. Consequently, SG-KAN yields more coherent target regions with fewer missing pixels and reduced background interference. These observations suggest that saliency-conditioned nonlinear mapping helps preserve discriminative target features during representation learning.

\begin{figure*}
    \centering
    \includegraphics[width=1.0\linewidth]{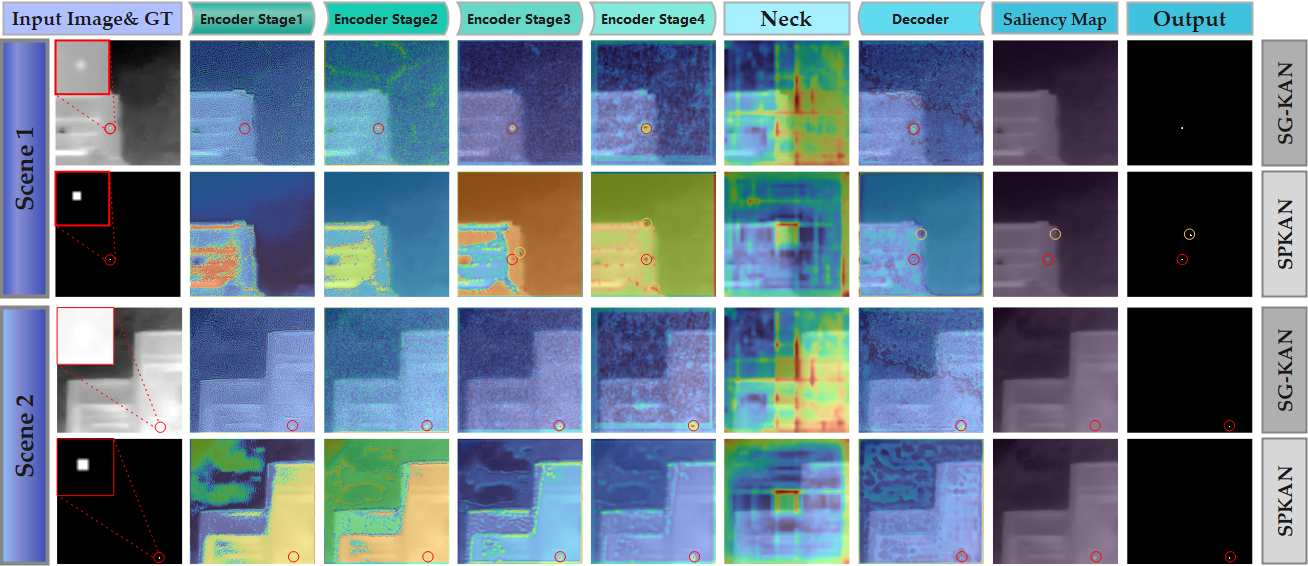}
    \caption{Visualization of hierarchical feature responses and detection results of SG-KAN and SP-KAN across two representative infrared scenes.}
    \label{fig:heatmap}
\end{figure*}

\textbf{3) Hierarchical Feature Visualization.}
Fig.~\ref{fig:heatmap} further compares the hierarchical feature responses of SG-KAN and SP-KAN across the encoder, neck, and decoder stages. SG-KAN exhibits different patterns of feature organization and produces cleaner final predictions in the illustrated scenes. These observations complement the quantitative results in Table~\ref{tab:full_comparison} and provide qualitative insights into saliency-conditioned representation learning.

\begin{table*}[t]
\centering
\caption{Ablation study of the core components of SG-KAN on SIRST3. IoU, $F_1$, and $P_d$ are in \%, while $F_a$ is in $10^{-6}$. Values marked $\dagger$ are preliminary complexity measurements pending checkpoint-based verification.}
\label{tab:component_ablation}
\resizebox{0.9\linewidth}{!}{%
\begin{tabular}{l|ccc|cccc|cc}
\toprule
\multirow{2}{*}{Method Variants}
& \multicolumn{3}{c|}{Components}
& \multicolumn{4}{c|}{SIRST3}
& \multicolumn{2}{c}{Complexity} \\
\cmidrule(lr){2-4}
\cmidrule(lr){5-8}
\cmidrule(lr){9-10}
& DLCE-Attn & SG-KANB & IR-SSKAL
& IoU$\uparrow$ & $F_1\uparrow$
& $P_d\uparrow$ & $F_a\downarrow$
& Params (M)$\downarrow$
& FLOPs (G)$\downarrow$ \\
\midrule
Baseline
& $\times$ & $\times$ & $\times$
& 79.28 & 88.62 & 95.12 & 18.92
& $3.940^{\dagger}$ & $4.250^{\dagger}$ \\

Model A
& \checkmark & $\times$ & $\times$
& 82.17 & 88.31 & 97.19 & 10.25
& $4.220^{\dagger}$ & $4.580^{\dagger}$ \\

Model B
& $\times$ & \checkmark & $\times$
& 82.87 & 90.58 & 97.27 & 10.12
& $5.240^{\dagger}$ & $4.620^{\dagger}$ \\

Model C
& \checkmark & \checkmark & $\times$
& 83.62 & 91.25 & 97.86 & 8.16
& $5.520^{\dagger}$ & $4.910^{\dagger}$ \\

\rowcolor{gray!20}
\textbf{SG-KAN}
& \checkmark & \checkmark & \checkmark
& \textbf{84.36} & \textbf{91.89}
& \textbf{98.59} & \textbf{7.32}
& 9.853 & $4.983^{\dagger}$ \\

\bottomrule
\end{tabular}%
}
\end{table*}

\subsection{Ablation Study} \label{subsec:ablation}

\subsubsection{Effectiveness of Core Component Integration}

\textbf{1) Component configurations.}
To examine the individual and complementary contributions of the proposed modules, we construct a common ablation baseline and progressively introduce DLCE-Attn, SG-KANB, and IR-SSKAL under the same SIRST3 data partition and training protocol. The baseline excludes all three proposed components and serves as a controlled reference rather than a direct reproduction of the published SP-KAN results. Model A introduces DLCE-Attn to incorporate local contrast cues and axial contextual interactions, whereas Model B adopts SG-KANB to condition the nonlinear and lightweight pathways on estimated target relevance. Model C combines these two modules while retaining the reference nonlinear mapping. The complete SG-KAN further incorporates IR-SSKAL within the nonlinear pathway. These configurations permit stepwise assessment of the components while retaining the overall encoder--decoder framework.

\begin{table*}[t]
\centering
\caption{Ablation study of DLCE-Attn on SIRST3. IoU, $F_1$, and $P_d$ are in \%, and $F_a$ is in $10^{-6}$. $k_s$ specifies the surround-window sizes across the five encoder stages. Best and second-best detection results are highlighted in red and blue, respectively. $\dagger$ denotes preliminary complexity values pending checkpoint-based verification.}
\label{tab:dlce_ablation}
\resizebox{0.9\linewidth}{!}{%
\begin{tabular}{l|ccc|cccc|cc}
\toprule
\multirow{2}{*}{Method Variants}
& \multicolumn{3}{c|}{Components}
& \multicolumn{4}{c|}{SIRST3}
& \multicolumn{2}{c}{Complexity} \\
\cmidrule(lr){2-4} \cmidrule(lr){5-8} \cmidrule(lr){9-10}
& Axial & Contrast & $k_s$
& IoU$\uparrow$ & $F_1\uparrow$ & $P_d\uparrow$ & $F_a\downarrow$
& Params (M)$\downarrow$ & FLOPs (G)$\downarrow$ \\
\midrule

CViT (Reference)
& -- & -- & --
& 82.72 & 90.51 & 97.47 & 9.58
& $4.380^{\dagger}$ & $4.710^{\dagger}$ \\

Axial-only
& $\checkmark$ & $\times$ & --
& 82.97 & 90.59 & 97.86 & 10.24
& $5.140^{\dagger}$ & $4.490^{\dagger}$ \\

Contrast-only
& $\times$ & $\checkmark$ & $[7,7,5, 5, 5]$
& 83.47 & 90.87 & 98.27 & 9.89
& $5.370^{\dagger}$ & $4.620^{\dagger}$ \\

DLCE-Attn (Fixed $5\times5$)
& $\checkmark$ & $\checkmark$ & $[5,5,5,5,5]$
& 83.92
& \cellcolor{blue!10}\underline{91.46}
& \cellcolor{blue!10}\underline{98.42}
& 8.72
& 9.853 & $5.140^{\dagger}$ \\

DLCE-Attn (Fixed $7\times7$)
& $\checkmark$ & $\checkmark$ & $[7,7,7,7,7]$
& \cellcolor{blue!10}\underline{84.25}
& 91.41 & 98.39
& \cellcolor{blue!10}\underline{7.45}
& 9.853 & $5.220^{\dagger}$ \\

\rowcolor{gray!20}
\textbf{DLCE-Attn (Ours)}
& $\checkmark$ & $\checkmark$ & $[7,7,5,5,5]$
& \cellcolor{red!15}\textbf{84.36}
& \cellcolor{red!15}\textbf{91.89}
& \cellcolor{red!15}\textbf{98.59}
& \cellcolor{red!15}\textbf{7.32}
& 9.853 & $4.983^{\dagger}$ \\

\bottomrule
\end{tabular}%
}
\end{table*}

\textbf{2) Quantitative analysis.}
Table~\ref{tab:component_ablation} evaluates the individual and complementary contributions of DLCE-Attn, SG-KANB, and IR-SSKAL. Introducing DLCE-Attn and SG-KANB individually improves IoU from 79.28\% to 82.17\% and 82.87\%, respectively, while their integration further increases IoU to 83.62\%. Incorporating IR-SSKAL yields the complete SG-KAN, achieving 84.36\% IoU and reducing $F_a$ to $7.32\times10^{-6}$. These results support the complementary roles of contrast-aware feature extraction and saliency-conditioned nonlinear representation learning.

\subsubsection{Analysis of DLCE-Attn Module}

\textbf{1) Variant configurations.}
To examine the complementary contributions of axial contextual interactions and local contrast modeling, we compare six encoder variants on SIRST3 while keeping the SG-KANB bottleneck, decoder, data partition, and training protocol unchanged. CViT (Reference) replaces DLCE-Attn with the original CViT module, whereas Axial-only and Contrast-only retain the corresponding branch of DLCE-Attn. To assess the stage-dependent contrast neighborhoods, we further compare complete two-branch variants using fixed $5\times5$ or $7\times7$ surround windows across all five stages. In contrast, the proposed DLCE-Attn adopts $k_s=[7,7,5,5,5]$, omitting the larger-scale center--surround response at the two deepest stages while retaining micro-contrast and finite-difference cues. These controlled variants isolate the effects of branch complementarity and stage-adaptive neighborhood selection.

\begin{table*}[t]
\centering
\caption{Ablation study of saliency-conditioned dual-path representation strategies on SIRST3. IoU, $F_1$, and $P_d$ are in \%, while $F_a$ is in $10^{-6}$. Best and second-best detection results are highlighted in red and blue, respectively. Values marked $\dagger$ are preliminary complexity estimates pending verification.}
\label{tab:dualpath_ablation}
\resizebox{1.0\linewidth}{!}{%
\begin{tabular}{l|ccc|cccc|cc}
\toprule
\multirow{2}{*}{Method Variants}
& \multicolumn{3}{c|}{Components}
& \multicolumn{4}{c|}{SIRST3}
& \multicolumn{2}{c}{Complexity} \\
\cmidrule(lr){2-4}
\cmidrule(lr){5-8}
\cmidrule(lr){9-10}
& KAN & Linear & Conditioning
& IoU$\uparrow$ & $F_1\uparrow$
& $P_d\uparrow$ & $F_a\downarrow$
& Params (M)$\downarrow$
& FLOPs (G)$\downarrow$ \\
\midrule

KAN-only
& \checkmark & $\times$ & None
& 81.87 & 89.37 & 97.19 & 10.24
& $4.680^{\dagger}$ & $4.230^{\dagger}$ \\

Linear-only
& $\times$ & \checkmark & None
& 81.14 & 88.79 & 97.41 & 10.87
& $4.840^{\dagger}$ & $4.420^{\dagger}$ \\

Direct Fusion
& \checkmark & \checkmark & None
& 83.84 & 90.86 & 98.17 & 8.93
& $5.420^{\dagger}$ & $4.690^{\dagger}$ \\

Output Conditioning
& \checkmark & \checkmark & Output
& \cellcolor{blue!10}\underline{84.27}
& \cellcolor{blue!10}\underline{91.28}
& \cellcolor{blue!10}\underline{98.42}
& \cellcolor{blue!10}\underline{7.91}
& $5.620^{\dagger}$ & $4.900^{\dagger}$ \\

\rowcolor{gray!20}
\textbf{Input Conditioning (Ours)}
& \checkmark & \checkmark & Input
& \cellcolor{red!15}\textbf{84.36}
& \cellcolor{red!15}\textbf{91.89}
& \cellcolor{red!15}\textbf{98.59}
& \cellcolor{red!15}\textbf{7.32}
& 9.853 & $4.983^{\dagger}$ \\

\bottomrule
\end{tabular}%
}
\end{table*}

\begin{table}[!t]
\centering
\caption{Ablation of asymmetric gradient feedback on SIRST3. On/Off indicates gradient flow through the corresponding gate to the saliency head. BG denotes background. IoU, $F_1$, and $P_d$ are in \%, and $F_a$ in $10^{-6}$.}
\label{tab:gradient_ablation}
\footnotesize
\setlength{\tabcolsep}{2.5pt}
\renewcommand{\arraystretch}{1.15}
\resizebox{\columnwidth}{!}{%
\begin{tabular}{l|cc|cccc}
\toprule
\multirow{2}{*}{Variants}
& \multicolumn{2}{c|}{Gradient Feedback}
& \multicolumn{4}{c}{SIRST3} \\
\cmidrule(lr){2-3}\cmidrule(lr){4-7}
& KAN & BG & IoU$\uparrow$ & $F_1\uparrow$ & $P_d\uparrow$ & $F_a\downarrow$ \\
\midrule
No Stop-Grad.
& On & On
& 84.21 & 91.47 & 98.31 & 7.41 \\
Detach KAN
& Off & On
& \cellcolor{blue!10}\underline{84.28}
& \cellcolor{blue!10}\underline{91.79}
& \cellcolor{blue!10}\underline{98.51}
& \cellcolor{red!15}\textbf{7.17} \\
\rowcolor{gray!20}
\textbf{Detach BG (Ours)}
& On & Off
& \cellcolor{red!15}\textbf{84.36}
& \cellcolor{red!15}\textbf{91.89}
& \cellcolor{red!15}\textbf{98.59}
& \cellcolor{blue!10}\underline{7.32} \\
\bottomrule
\end{tabular}%
}
\end{table}

\begin{table*}[t]
\centering
\caption{Robustness comparison on SIRST3 under Gaussian, stripe, and mixed noise. IoU, $F_1$, and $P_d$ are reported in \%, and $F_a$ in $10^{-6}$. Best and second-best reported results are highlighted in red and blue, respectively. Results for methods are taken from SP-KAN~\cite{yuan2026spkan}.}
\label{tab:robustness_sgkan}
\resizebox{0.87\linewidth}{!}{%
\begin{tabular}{l|cccc|cccc|cccc}
\toprule
\multirow{2}{*}{Methods}
& \multicolumn{4}{c|}{Gaussian Noise}
& \multicolumn{4}{c|}{Stripe Noise}
& \multicolumn{4}{c}{Mixed Noise} \\
\cmidrule(lr){2-5} \cmidrule(lr){6-9} \cmidrule(lr){10-13}
& IoU$\uparrow$ & $F_1\uparrow$ & $P_d\uparrow$ & $F_a\downarrow$
& IoU$\uparrow$ & $F_1\uparrow$ & $P_d\uparrow$ & $F_a\downarrow$
& IoU$\uparrow$ & $F_1\uparrow$ & $P_d\uparrow$ & $F_a\downarrow$ \\
\midrule

ACM \cite{dai2021asymmetric}
& 20.30 & 33.75 & 24.76 & \cellcolor{red!15}\textbf{11.56}
& 53.25 & 69.49 & 77.99 & 52.83
& 17.08 & 29.18 & 19.58 & \cellcolor{red!15}\textbf{9.927} \\

ALCNet \cite{dai2021attentional}
& 30.32 & 46.53 & 37.78 & \cellcolor{blue!10}\underline{14.68}
& 57.58 & 73.07 & 83.49 & 41.36
& 24.73 & 39.66 & 30.37 & \cellcolor{blue!10}\underline{13.86} \\

MTU-Net \cite{wu2023mtu}
& 40.11 & 57.26 & 45.71 & 22.79
& 47.69 & 64.58 & 60.32 & 71.69
& 28.02 & 43.78 & 33.23 & 24.98 \\

RDIAN \cite{sun2023receptive}
& 30.10 & 46.27 & 41.90 & 164.0
& 36.90 & 58.02 & 51.32 & \cellcolor{blue!10}\underline{32.49}
& 19.85 & 33.12 & 24.44 & 107.5 \\

DNANet \cite{li2022dense}
& 23.53 & 38.10 & 55.02 & 728.9
& 43.91 & 61.02 & 71.95 & 139.2
& 19.45 & 32.57 & 38.84 & 503.7 \\

UIU-Net \cite{wu2022uiu}
& 41.01 & 58.16 & 47.08 & 49.96
& 49.41 & 66.14 & 56.30 & \cellcolor{red!15}\textbf{29.83}
& 26.68 & 42.12 & 32.70 & 33.69 \\

SP-KAN \cite{yuan2026spkan}
& \cellcolor{blue!10}\underline{45.68}
& \cellcolor{blue!10}\underline{62.72}
& \cellcolor{red!15}\textbf{71.95}
& 70.62
& \cellcolor{blue!10}\underline{61.73}
& \cellcolor{red!15}\textbf{76.34}
& \cellcolor{blue!10}\underline{85.08}
& 70.14
& \cellcolor{blue!10}\underline{35.91}
& \cellcolor{blue!10}\underline{52.85}
& \cellcolor{blue!10}\underline{55.98}
& 67.33 \\

\midrule
\rowcolor{gray!20}
\textbf{SG-KAN (Ours)}
& \cellcolor{red!15}\textbf{46.36}
& \cellcolor{red!15}\textbf{64.59}
& \cellcolor{blue!10}\underline{65.17}
& 50.49
& \cellcolor{red!15}\textbf{62.49}
& \cellcolor{blue!10}\underline{75.42}
& \cellcolor{red!15}\textbf{86.29}
& 71.28
& \cellcolor{red!15}\textbf{36.27}
& \cellcolor{red!15}\textbf{53.27}
& \cellcolor{red!15}\textbf{57.14}
& 65.17 \\

\bottomrule
\end{tabular}%
}
\end{table*}

\textbf{2) Quantitative analysis.}
As shown in Table~\ref{tab:dlce_ablation}, the CViT reference achieves 82.72\% IoU and an $F_a$ of $9.58\times10^{-6}$. Axial-only slightly increases IoU to 82.97\% but raises $F_a$ to $10.24\times10^{-6}$, suggesting that contextual modeling alone does not consistently suppress false responses. Contrast-only improves IoU to 83.47\% and $P_d$ to 98.27\%, indicating the contribution of explicit local contrast cues. Combining both branches with fixed $5\times5$ and $7\times7$ neighborhoods further increases IoU to 83.92\% and 84.25\%, respectively. The full stage-adaptive DLCE-Attn achieves the best detection performance, with 84.36\% IoU, 91.89\% $F_1$, 98.59\% $P_d$, and an $F_a$ of $7.32\times10^{-6}$. Compared with CViT, it improves IoU by 1.64 percentage points and reduces $F_a$ by $2.26\times10^{-6}$. Relative to the stronger fixed $7\times7$ variant in terms of IoU, it yields smaller additional gains of 0.11, 0.48, and 0.20 percentage points in IoU, $F_1$, and $P_d$, respectively. The fixed-window and stage-adaptive DLCE-Attn variants have identical parameter counts, indicating that these gains do not arise from increased model capacity. Overall, the results support the complementary roles of local contrast and axial context, with a modest additional benefit from stage-adaptive neighborhood selection.

\subsubsection{Analysis of Saliency-Conditioned Dual-Path Representation Learning}

\textbf{1) Variant configurations.}
To isolate the roles of complementary feature mapping and saliency conditioning, we compare five variants of SG-KANB under the same experimental protocol. KAN-only and Linear-only retain the nonlinear KAN mapping and the lightweight background pathway, respectively. Direct Fusion combines the two pathway outputs without saliency guidance. Output Conditioning applies saliency weights after the branch-specific transformations, whereas the proposed Input Conditioning modulates their inputs before feature mapping. Specifically, target-weighted features are processed by the KAN pathway, while complementary background-oriented features are retained by the lightweight pathway. Both pathways remain active, and the saliency estimation head is optimized using the detection objective without additional saliency annotations.

\textbf{2) Quantitative analysis.}
Table~\ref{tab:dualpath_ablation} presents the results on SIRST3. The KAN-only and Linear-only variants achieve IoU scores of 81.87\% and 81.14\%, respectively, indicating that nonlinear mapping provides better spatial overlap in isolation, although Linear-only yields a slightly higher $P_d$ (97.41\% versus 97.19\%). Direct Fusion improves IoU to 83.84\% and $F_1$ to 90.86\%, while reducing $F_a$ to $8.93\times10^{-6}$. Incorporating output-level conditioning further yields 84.27\% IoU, 91.28\% $F_1$, and 98.42\% $P_d$, with an $F_a$ of $7.91\times10^{-6}$. The proposed Input Conditioning achieves the best results across all four detection metrics, attaining 84.36\% IoU, 91.89\% $F_1$, and 98.59\% $P_d$, with an $F_a$ of $7.32\times10^{-6}$. Compared with Output Conditioning, this corresponds to gains of 0.09, 0.61, and 0.17 percentage points in IoU, $F_1$, and $P_d$, respectively, together with a reduction of $0.59\times10^{-6}$ in $F_a$. These modest but consistent improvements suggest that modulating features before nonlinear mapping is beneficial beyond unguided or output-conditioned dual-path fusion.

\begin{figure}
    \centering
    \includegraphics[width=1\linewidth]{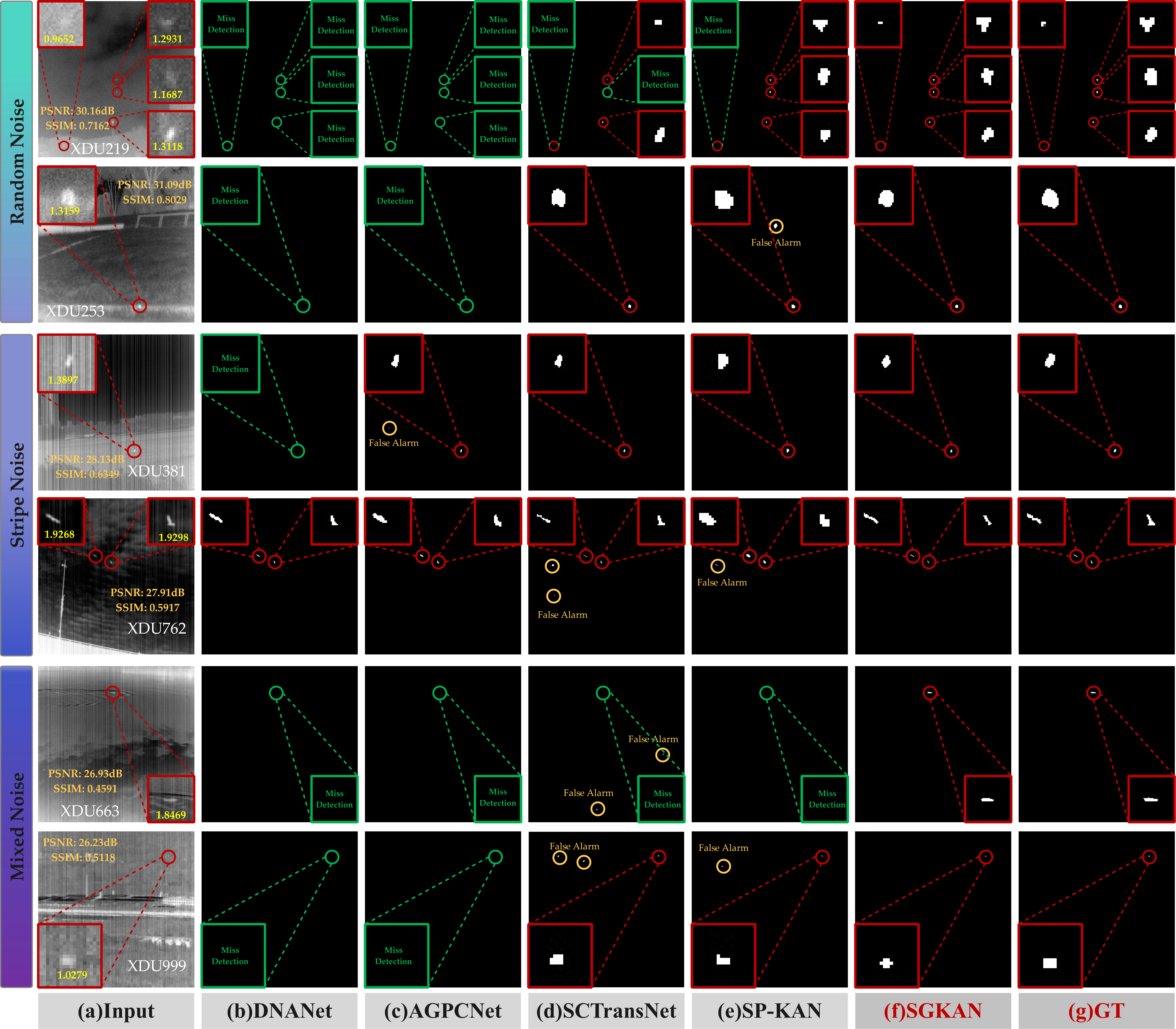}
    \caption{Qualitative comparison under Gaussian, stripe, and mixed noise. Red boxes indicate correctly detected targets, \textcolor{green}{green} boxes indicate missed detections, and \textcolor{yellow}{yellow} circles indicate false alarms. The \textcolor{orange}{orange} texts in the lower-left corner of each input image show the PSNR and SSIM values.}
    \label{fig:noise}
\end{figure}

\subsubsection{Analysis of Asymmetric Gradient Feedback}

\textbf{1) Gradient-feedback configurations.}
To examine how gradient feedback influences saliency-conditioned representation learning, we compare three training strategies that preserve the same SG-KANB architecture and forward computation. Without stop-gradient, both the KAN and background gates transmit detection-loss gradients to the shared saliency estimation head. Detaching the KAN gate instead allows direct gradient feedback to the saliency head only through the background gate. In contrast, our asymmetric strategy detaches the background gate while retaining gradient flow through the KAN gate, thereby directing gate-mediated saliency learning toward the nonlinear pathway. Importantly, the lightweight background pathway remains active and trainable, and gradients can still propagate through its transformation parameters and input features. Thus, the three variants differ only in how the saliency estimation head receives gradients through the two gates, without altering inference-time computation.

\textbf{2) Quantitative analysis.}
Table~\ref{tab:gradient_ablation} summarizes the results on SIRST3. Without stop-gradient, the model achieves 84.21\% IoU, 91.47\% $F_1$, and 98.31\% $P_d$, with an $F_a$ of $7.41\times10^{-6}$. Detaching the KAN gate improves IoU to 84.28\% and $P_d$ to 98.51\%, while achieving the lowest $F_a$ of $7.17\times10^{-6}$. Our strategy, which detaches the background gate, obtains the highest IoU (84.36\%), $F_1$ (91.89\%), and $P_d$ (98.59\%), with an $F_a$ of $7.32\times10^{-6}$. Relative to the no-stop-gradient variant, these correspond to gains of 0.15, 0.42, and 0.28 percentage points in IoU, $F_1$, and $P_d$, respectively, together with a reduction of $0.09\times10^{-6}$ in $F_a$. However, our strategy yields a slightly higher false-alarm rate than detaching the KAN gate, indicating a trade-off rather than uniform superiority. As all variants retain identical inference-time operations, their parameter counts and FLOPs are unchanged. Overall, the modest gains suggest that asymmetric gradient feedback can influence saliency-conditioned learning without increasing model complexity.






\subsection{Robustness and Generalization}

\subsubsection{Noise Robustness of SG-KAN}

To evaluate the robustness of SG-KAN against noise perturbations, we follow the SIRST3 protocol of SP-KAN~\cite{yuan2026spkan}, considering Gaussian noise ($\sigma\in[0,0.04]$), stripe noise ($\sigma\in[0,0.08]$), and their combination (mixed noise). As shown in Table~\ref{tab:robustness_sgkan}, SG-KAN achieves the highest IoU scores of 46.36\%, 62.49\%, and 36.27\% under the three noise conditions, outperforming SP-KAN by 0.68, 0.76, and 0.36 percentage points, respectively. Under Gaussian noise, SG-KAN reduces $F_a$ from $70.62\times10^{-6}$ to $50.49\times10^{-6}$, although $P_d$ decreases from 71.95\% to 65.17\%, indicating a trade-off between target detection and false alarm suppression. Under stripe noise, SG-KAN improves $P_d$ to 86.29\%, while exhibiting a slightly higher $F_a$ than SP-KAN. Notably, under mixed noise, SG-KAN achieves 36.27\% IoU, 53.27\% $F_1$, and 57.14\% $P_d$, with an $F_a$ of $65.17\times10^{-6}$, improving all four metrics over SP-KAN. These results demonstrate consistent gains in segmentation overlap across different noise perturbations, while revealing scenario-dependent trade-offs between detection sensitivity and false alarm suppression.

\begin{figure}
    \centering
    \includegraphics[width=1\linewidth]{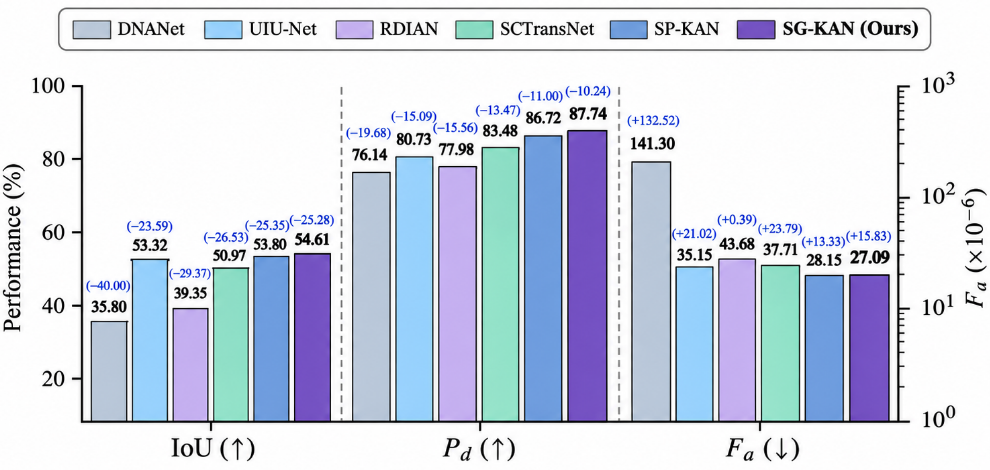}
    \caption{Cross-dataset generalization from NUDT-SIRST to SIRST V1. Parentheses denote changes relative to in-domain results, in percentage points for IoU and $P_d$, and $10^{-6}$ for $F_a$.}
    \label{fig:generalization}
\end{figure}

\subsubsection{Generalization of SG-KAN}

To evaluate the cross-dataset generalization capability of SG-KAN, we follow the protocol of SP-KAN~\cite{yuan2026spkan}, where models trained on NUDT-SIRST are directly evaluated on the SIRST V1 test set without target-domain fine-tuning. As shown in Fig.~\ref{fig:generalization}, SG-KAN achieves the best performance across all three metrics, obtaining 54.61\% IoU, 87.74\% $P_d$, and an $F_a$ of $27.09\times10^{-6}$. Compared with its in-domain performance on SIRST V1, IoU and $P_d$ decrease by 25.28 and 10.24 percentage points, respectively, while $F_a$ increases by $15.83\times10^{-6}$. In comparison, SP-KAN exhibits larger decreases of 25.35 and 11.00 percentage points in IoU and $P_d$, respectively, but a smaller $F_a$ increase of $13.33\times10^{-6}$. Nevertheless, SG-KAN outperforms SP-KAN under cross-dataset evaluation by 0.81 and 1.02 percentage points in IoU and $P_d$, respectively, while reducing $F_a$ by $1.06\times10^{-6}$. These results suggest that saliency-conditioned nonlinear representation learning provides favorable cross-dataset detection performance, although substantial performance degradation and false-alarm sensitivity remain under changes in the training domain.

%% file: contents/8-conclusion.tex
\section{Conclusion} \label{sec:conclusion}

In this paper, we propose SG-KAN, a saliency-conditioned nonlinear representation learning framework for infrared small target detection, which shifts the emphasis from uniform nonlinear mapping to differentiated feature representation according to estimated target relevance. Specifically, DLCE-Attn integrates multi-scale local contrast cues with axial contextual interactions to enhance target--background discrimination. SG-KANB employs complementary input modulation to guide nonlinear KAN mapping and lightweight background processing, while IR-SSKAL aligns intermediate feature inputs with the underlying sparse sine function grid. Furthermore, asymmetric gradient feedback regulates saliency learning without introducing additional inference-time computation. Extensive experiments demonstrate that SG-KAN achieves competative scores cross four datasets, respectively. Ablation studies support the complementary contributions of contrast-aware feature extraction and saliency-conditioned nonlinear mapping, while noise robustness and cross-dataset experiments reveal favorable detection performance under challenging conditions. Future work will focus on reducing the computational overhead of nonlinear mappings and improving the stability of saliency conditioning under severe noise perturbations and domain shifts.